%% file: main.tex
\documentclass[10pt,a4paper,twocolumn]{article}
\usepackage[T1]{fontenc}
\usepackage[utf8]{inputenc}
\usepackage{lmodern}
\usepackage[a4paper,left=18mm,right=18mm,top=20mm,bottom=22mm,columnsep=6mm]{geometry}
\usepackage{graphicx}
\usepackage{amsmath,amssymb,amsfonts}
\usepackage{booktabs,array,tabularx,makecell,multirow}
\usepackage[table]{xcolor}
\usepackage{caption}
\usepackage{subcaption}
\usepackage{placeins}
\usepackage{stfloats}
\usepackage[numbers,sort&compress,square]{natbib}
\usepackage{microtype}
\usepackage{url}
\usepackage[hidelinks]{hyperref}
\hypersetup{
  pdftitle={KiMamba-FS: Kinematic Keyframe Selection and Text-Guided Mamba for Few-Shot Sign Language Recognition},
  pdfauthor={Trong Tran; Duc Cuong Pham; Dat Tran-Anh; Van Thuong Vu; Nam Vu},
  pdfsubject={Few-shot sign language recognition using text-guided state space models},
  pdfkeywords={Sign language recognition, Few-shot learning, State space models, Mamba, Contrastive learning}
}

\title{KiMamba-FS: Kinematic Keyframe Selection and Text-Guided Mamba for Few-Shot Sign Language Recognition}
\author{%
  \normalsize Trong Tran\textsuperscript{1}, Duc Cuong Pham\textsuperscript{1}, Dat Tran-Anh\textsuperscript{3},
  Van Thuong Vu\textsuperscript{2}, Nam Vu\textsuperscript{1,2,*}\\[8pt]
  \parbox{0.97\textwidth}{\centering\small
    \textsuperscript{1}Faculty of Artificial Intelligence, Posts and Telecommunications Institute of Technology, Hanoi, Vietnam\\[3pt]
    \textsuperscript{2}Young Innovation Research Laboratory on Digital Technology,\\
    Posts and Telecommunications Institute of Technology, Hanoi, Vietnam\\[3pt]
    \textsuperscript{3}Faculty of Information Technology, Thuyloi University, Hanoi, Vietnam\\[5pt]
    \textsuperscript{*}Corresponding author: \href{mailto:namvh@ptit.edu.vn}{\texttt{namvh@ptit.edu.vn}}
  }%
}
\date{}

\begin{document}
\raggedbottom
\twocolumn[{%
\begin{@twocolumnfalse}
\maketitle
\begin{abstract}
Few-Shot Sign Language Recognition (FSLR) aims to recognize unseen sign
categories from only a few labeled examples, reducing the dependence on large
annotated corpora. This task remains challenging because sign videos contain
fine-grained spatiotemporal dynamics, while supervision is highly limited.
Although Transformer-based models can capture long-range temporal dependencies,
their quadratic complexity with respect to sequence length limits their
efficiency for video modeling. In contrast, Mamba provides linear-time sequence
modeling, making it suitable for efficient temporal representation learning. We present KiMamba-FS, a text-guided Mamba framework for FSLR.
The framework consists of three main components. First,
Kinematic Keyframe Selection uses hand, mouth, and facial motion to
select informative frames, reducing redundant or weakly discriminative temporal
content. Second, a Fragment-Temporal Mamba branch models local sign-motion patterns within multi-scale temporal fragments and aggregates long-range dependencies over the reconstructed sequence. Third, a text-video contrastive objective aligns video representations with
sign gloss embeddings, encouraging a semantically structured feature space for
few-shot recognition. Experiments on WLASL, ASL Citizen, and VSL show that
KiMamba-FS achieves strong performance over representative few-shot
baselines across multiple $N$-way $1$-shot settings while maintaining favorable
efficiency for temporal modeling. The source code is publicly available at
\url{https://github.com/trantrongnb/KiMamba-FS.git}.

\end{abstract}
\begin{center}
\small\textbf{Keywords:} Sign language recognition; Few-shot learning; State space models; Mamba; Contrastive learning
\end{center}
\vspace{6pt}
\end{@twocolumnfalse}
}]

\input{sections/introduction}
\input{sections/related_work}
\input{sections/method}
\input{sections/experimental}
\input{sections/conclusion}

\FloatBarrier

\section*{CRediT authorship contribution statement}

Trong Tran:
Conceptualization, Methodology, Software, Validation, Formal analysis,
Investigation, Data curation, Writing -- original draft, Visualization.

Duc Cuong Pham:
Methodology, Validation, Formal analysis, Writing -- review and editing.

Dat Tran-Anh:
Methodology, Investigation, Writing -- review and editing.

Van Thuong Vu:
Software, Validation, Investigation, Writing -- review and editing.

Nam Vu:
Conceptualization, Supervision, Project administration,
Writing -- review and editing.

\section*{Declaration of competing interest}

The authors declare that they have no known competing financial interests or
personal relationships that could have appeared to influence the work reported
in this paper.

\section*{Data availability}

The data that support the findings of this study are available from the
corresponding author upon reasonable request.

\FloatBarrier
\begingroup
\small
\setlength{\bibsep}{2pt plus 1pt minus 1pt}
\bibliographystyle{unsrtnat}
\bibliography{references}
\endgroup

\end{document}

%% file: sections/introduction.tex
\section{Introduction}
\label{sec:sections/introduction}

\begin{figure*}[t]
    \centering
    \includegraphics[width=\textwidth]{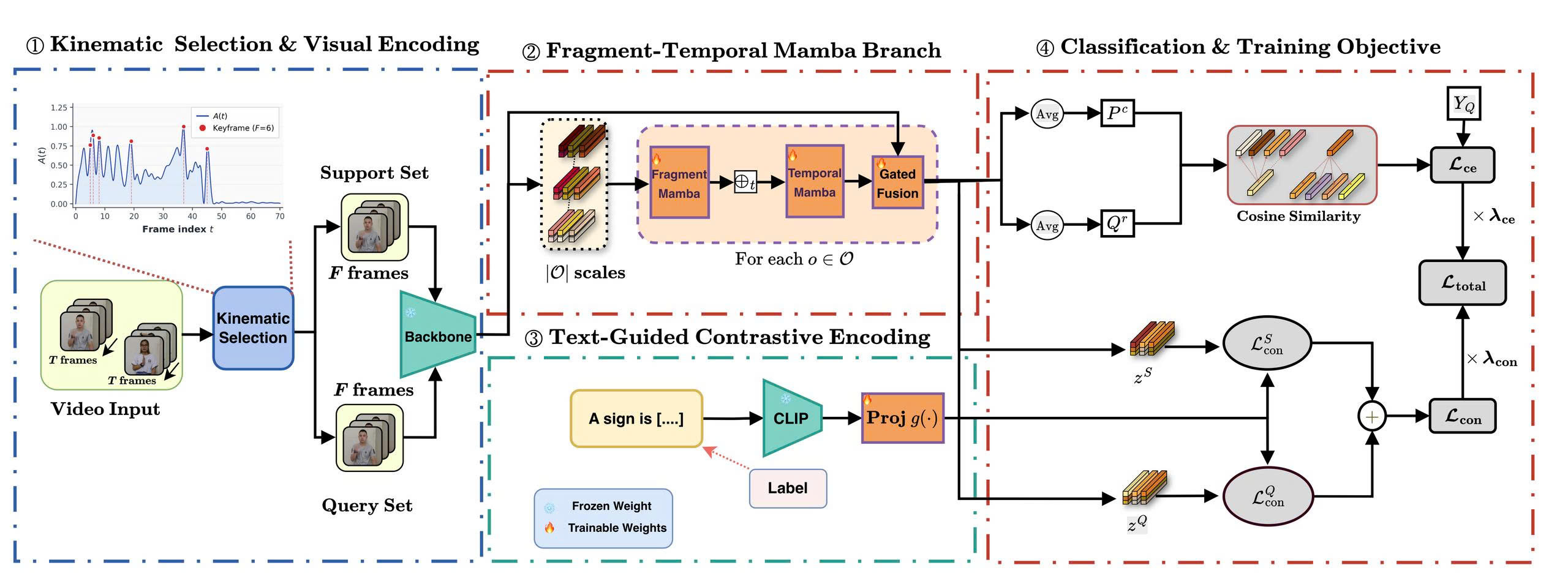}
    \caption{
Overview of the proposed KiMamba-FS framework. The framework consists
of four components: \textcircled{\scriptsize 1} \textit{Kinematic
Selection and Visual Encoding}, which selects motion-informative frames
from support and query videos and extracts frame-level visual features;
\textcircled{\scriptsize 2} \textit{Fragment-Temporal Mamba}, which
captures short-range sign-motion patterns within temporal fragments
and sequence-level dependencies over the reconstructed sequence at
multiple temporal granularities; \textcircled{\scriptsize 3}
\textit{Text-Guided Contrastive Encoding}, which aligns video
representations with sign-gloss embeddings through support-level and
query-level contrastive losses; and \textcircled{\scriptsize 4}
\textit{Classification and Training Objective}, which constructs visual
class prototypes, classifies query videos using cosine similarity, and
combines the classification and contrastive objectives. Here,
$\oplus_t$ denotes temporal concatenation, while $\mathrm{Avg}$ denotes
the averaging operations used to obtain video-level representations
and class prototypes.
    }
    \label{fig:signtmamba_arch}
\end{figure*}

Sign Language Recognition (SLR) aims to bridge the communication gap between the
Deaf and hard-of-hearing community and the hearing world~\citep{rastgoo2021sign}.
Despite recent progress driven by deep learning, building robust SLR systems
still relies on large-scale annotated video corpora, which are costly and
time-consuming to collect~\citep{jiang2024signclip}. This limitation becomes more
critical for low-resource sign languages and newly introduced vocabularies, where
only a few labeled examples may be available. Few-Shot Sign Language Recognition (FSLR) addresses this problem by
recognizing unseen sign categories from a small support set \citep{bilge2024cross}.     However, FSLR remains challenging because different signs are often
distinguished by subtle hand, mouth, and facial motions over time, while the
number of labeled examples for each novel class is highly limited~\citep{shterionov2024pipeline}.

Temporal modeling is a central challenge in FSLR, as sign videos often contain
long frame sequences while discriminative motion patterns may occur only in
short, localized temporal segments. Existing video recognition models commonly rely on Convolutional
Neural Networks~\citep{carreira2017quo} or Vision
Transformers~\citep{dosovitskiy2020image}. While Transformers are effective at
capturing long-range dependencies, their self-attention mechanism scales
quadratically with sequence length, leading to high memory and computation costs
for long video inputs~\citep{vaswani2017attention}. State Space Models, especially
Mamba~\citep{gu2023mamba}, provide an efficient alternative by modeling sequential
dependencies in linear time. Recent video models such as
VideoMamba~\citep{li2024videomamba} show the potential of Mamba-style temporal
modeling for video representation learning, and this direction has also been
explored for few-shot video recognition~\citep{huang2025manta}.

Efficient sequence modeling alone is not sufficient for few-shot sign language
recognition. Signs are not uniformly informative over time: a video may contain
preparation, transition, holding, and resting phases, while the lexical content is
often concentrated around motion-intensive moments involving the hands, mouth,
and face~\citep{kindirouglu2019temporal}. Uniform sampling, which is widely used in few-shot video recognition pipelines
\citep{wang2023molo,perrett2021temporal}, may therefore select redundant
frames and miss important articulatory changes. In addition, visual matching alone provides
limited supervision when only a few support examples are available \citep{an2026multimodal}. Visually
similar signs may have different meanings, while semantically related signs may
have different appearances \citep{lim2023scl}. Sign glosses can provide an additional source of
supervision beyond visual similarity~\citep{jiang2024signclip,radford2021learning}.

To  address these challenges, we propose KiMamba-FS, a text-guided
Mamba framework for few-shot sign language recognition, as illustrated in
Fig.~\ref{fig:signtmamba_arch}. Instead of uniformly sampling frames, the proposed
method selects frames with clear hand, mouth, and facial motion, allowing the
model to focus on more informative parts of a sign video. The selected frames are then processed by a multi-scale Mamba branch, which
captures local sign-motion patterns and long-range temporal dependencies across
multiple temporal scales. To further support learning
from only a few examples, we align video representations with sign gloss
embeddings through a text-video contrastive objective.

Our main contributions are summarized as follows:
\begin{itemize}
    \item We propose KiMamba-FS, a text-guided Mamba framework for
    few-shot sign language recognition under limited labeled supervision.

    \item We introduce Kinematic Keyframe Selection, which selects
    informative frames using hand, mouth, and facial motion, reducing the effect
    of redundant frames from uniform sampling.

\item We design an order-preserving Fragment--Temporal Mamba branch
that models local sign-motion patterns within temporal fragments and
aggregates long-range dependencies over the reconstructed sequence.

    \item We design a text-video contrastive objective that aligns sign video
    representations with gloss embeddings, providing additional supervision for
    few-shot recognition.
\end{itemize}

%% file: sections/related_work.tex
\section{Related Work}
\label{sec:sections/related_work}

\subsection{Few-Shot Sign Language Recognition}
Few-shot learning aims to recognize novel categories from a small number of
labeled examples. Representative approaches include metric-based methods such as
Matching Networks~\citep{vinyals2016matching}, Prototypical
Networks~\citep{snell2017prototypical}, and Relation
Networks~\citep{sung2018learning}, as well as optimization-based methods such as
MAML~\citep{finn2017model}. These methods learn either a transferable embedding
space or an initialization that can be adapted to new tasks with limited
supervision.

Few-shot action recognition (FSAR) extends few-shot learning to video,
where support and query samples must be compared under temporal
variation and cross-video misalignment
\citep{deng2023exploring,yu2024ftan}. Representative methods include
OTAM~\citep{cao2020few}, which performs differentiable temporal
alignment; TRX~\citep{perrett2021temporal}, which matches temporal
sub-sequences through cross-attention; and HyRSM~\citep{wang2022hybrid},
which models within-video and cross-video relations for set matching.
More recent methods such as STRM~\citep{thatipelli2022spatio} and
MoLo~\citep{wang2023molo} further improve spatiotemporal and
motion-oriented representations for few-shot video recognition.

Few-shot sign language recognition (FSLR) introduces additional
challenges beyond generic few-shot video recognition, as sign
categories may be distinguished by subtle hand, mouth, and facial
motions that occur only within short temporal intervals. Existing sign
language recognition approaches commonly rely on either RGB appearance
or pose-based representations. RGB-based methods have adopted video
backbones such as I3D~\citep{carreira2017quo} on word-level benchmarks
such as WLASL~\citep{li2020word}, while pose-based approaches exploit
skeletal structure to emphasize signer motion. For example,
ST-GCN~\citep{yan2018spatial} models skeleton sequences using
spatiotemporal graph convolutions, and SAM-SLR~\citep{jiang2021skeleton}
incorporates skeleton-aware modeling for sign language recognition.

Our method uses kinematic cues to identify motion-informative frames,
while recognition is performed on visual representations using
Fragment-Temporal Mamba modeling.

\subsection{State Space Models for Efficient Video Modeling}

State Space Models (SSMs) provide an alternative to attention-based sequence
modeling for long inputs. S4~\citep{gu2021efficiently} introduced a structured
state-space parameterization for modeling long-range dependencies efficiently.
Mamba~\citep{gu2023mamba} further introduces input-dependent selective parameters
and an efficient scan implementation, enabling linear-time sequence modeling.
Mamba-2~\citep{dao2024transformers} further develops this direction through
State Space Duality, providing an efficient formulation for selective
state-space modeling. These properties make SSMs suitable for video tasks,
where the number of frames can be large.

Recent work has applied Mamba-style models to visual representation learning.
Vision Mamba~\citep{zhu2024vision} replaces self-attention with bidirectional SSM
blocks for image representation, while VMamba~\citep{liu2024vmamba} uses
multi-directional scanning to model spatial structure. For video,
VideoMamba~\citep{li2024videomamba} demonstrates that SSM-based modeling can
capture motion and long-range temporal context efficiently. While Manta~\citep{huang2025manta} employs bidirectional Mamba modeling
for long-subsequence FSAR, KiMamba-FS maintains the original temporal
direction throughout fragment-level and sequence-level modeling.

\subsection{Cross-Modal Sign Representation}

Contrastive vision-language learning aligns visual and textual
representations in a shared embedding space.
CLIP~\citep{radford2021learning} demonstrates that image--text
contrastive learning can produce transferable visual representations.
For video understanding, ActionCLIP~\citep{wang2021actionclip}
formulates action recognition as video--text matching and shows that
language supervision can improve transfer to action recognition tasks.

Recent FSAR studies have further explored multimodal and semantic
supervision for prototype learning. Wang et al.~\citep{wang2024clip}
leverage the semantic priors of CLIP through video--text contrastive
learning and prototype modulation, while Guo
et al.~\citep{guo2025consistency} combine multimodal representations
with prototype consistency and motion compensation.

Language supervision is also relevant to sign language recognition
because sign categories are naturally associated with gloss-level
semantics. Cross-modal supervision has therefore been explored in
continuous sign language recognition. Feng
et al.~\citep{feng2024dfcnet} introduce cross-modal dynamic feature
contrast to enhance visual--text alignment, while Yang
et al.~\citep{yang2025acmc} employ adaptive multi-grained contrastive
learning to strengthen cross-modal alignment at different semantic
levels.

For FSLR, such semantic supervision is particularly useful because
class representations must be estimated from only a few support
videos. Motivated by this observation, we introduce a text-video
contrastive objective that aligns sign video representations with
gloss embeddings during training. This provides semantic supervision
beyond visual prototype matching and improves representation learning
under limited support examples.

%% file: sections/method.tex
\section{Method}
\label{sec:sections/method}
\begin{table}[htbp]
\centering
\caption{Main notation used in KiMamba-FS.}
\label{tab:notation}

\scriptsize
\setlength{\tabcolsep}{3.5pt}
\renewcommand{\arraystretch}{1.18}
\arrayrulecolor{black!70}

\begin{tabularx}{0.97\columnwidth}{
|>{\centering\arraybackslash}p{0.32\columnwidth}
|>{\raggedright\arraybackslash}X|
}
\hline

\rowcolor{gray!18}
\textbf{Notation}
&
\centering\arraybackslash\textbf{Meaning}
\\
\hline

$\mathcal{S},\mathcal{Q}$
&
Support and query sets.
\\

$N,K,F,D$
&
Episode classes, shots, selected frames, and feature dimension.
\\

$X_f$
&
Input frame-level feature sequence.
\\

$\mathcal{O},o,N_o$
&
Granularity set, a granularity, and its number of fragments.
\\

$X_i^{(o)},E_i^{(o)}$
&
Input and refined representations of fragment $i$.
\\

$\phi_{\mathrm{frag}}^{(o)},\psi^{(o)}$
&
Granularity-specific Fragment and Temporal Mamba transformations.
\\

$\Pi_{\mathrm{frag}}^{(o)},\Pi_{\mathrm{temp}}^{(o)}$
&
Granularity-specific fragment and temporal projections.
\\

$E^{(o)},\tilde{X}_{f,o}$
&
Reconstructed and temporally enhanced sequences.
\\

$M_o,R_o,\alpha_o$
&
Scale context, importance score, and normalized scale weight.
\\

$\hat{X}_f$
&
Final fused temporal representation.
\\

$\hat{S}_f^{c,k},\hat{Q}_f^r$
&
Enhanced support and query sequences.
\\

$t^c,z_s^{c,k},z_q^r$
&
Text, support-video, and query-video embeddings.
\\

$P^c,Q^r$
&
Visual class prototype and query representation.
\\

$s(r,c)$
&
Query-to-class cosine similarity.
\\

\hline
\end{tabularx}

\arrayrulecolor{black}
\end{table}

\subsection{Problem Definition}
\label{sec:problem}

We study few-shot sign language recognition under the episodic $N$-way
$K$-shot setting. In each episode, the support set and query set are

\begin{equation}
\scalebox{0.9}{$
\mathcal{S}
=
\{(V^{S}_{c,k},c)\}_{c=1,k=1}^{N,K},
\qquad
\mathcal{Q}
=
\{(V^{Q}_{r},y_r)\}_{r=1}^{|\mathcal{Q}|}
$}
\label{eq:episode}
\end{equation}

Here, $V^{S}_{c,k}$ is the $k$-th support video of class $c$, and
$V^{Q}_{r}$ is a query video with label $y_r$. The goal is to classify each
query into one of the $N$ episode classes using only the support examples.

\subsection{Overall Architecture}
\label{sec:overall}
Figure~\ref{fig:signtmamba_arch} shows the overall architecture of
KiMamba-FS, which consists of four components. First, kinematic
selection identifies informative frames based on hand, mouth, and
facial motion, while a visual encoder extracts frame-level features.
Second, the Fragment-Temporal Mamba branch captures local sign-motion
patterns within temporal fragments at different granularities and
models sequence-level dependencies over the reconstructed sequence.
Third, the text-guided contrastive branch aligns video representations
with their corresponding sign-gloss embeddings. Finally, visual class
prototypes are constructed from the support representations, and query
videos are classified according to their cosine similarities to these
prototypes. The complete model is jointly optimized using the
classification and contrastive objectives.
\subsection{Kinematic Selection and Visual Encoding}
\label{sec:feature_extraction}

\noindent\emph{\textbf{Kinematic selection.}}
Given a video with $T$ frames, we first extract frame-level landmarks using
MediaPipe Holistic \citep{lugaresi2019mediapipe}. This preprocessing step
provides body, hand, and facial keypoints for each frame, from which we construct
three motion groups:
$\mathcal{P}=\{\mathrm{hand},\mathrm{mouth},\mathrm{face}\}$. The hand group
contains left- and right-hand landmarks, while the mouth and face groups are
formed from the corresponding facial landmarks.

\noindent
\begin{minipage}{\columnwidth}
    \centering
    \includegraphics[
        width=\linewidth
    ]{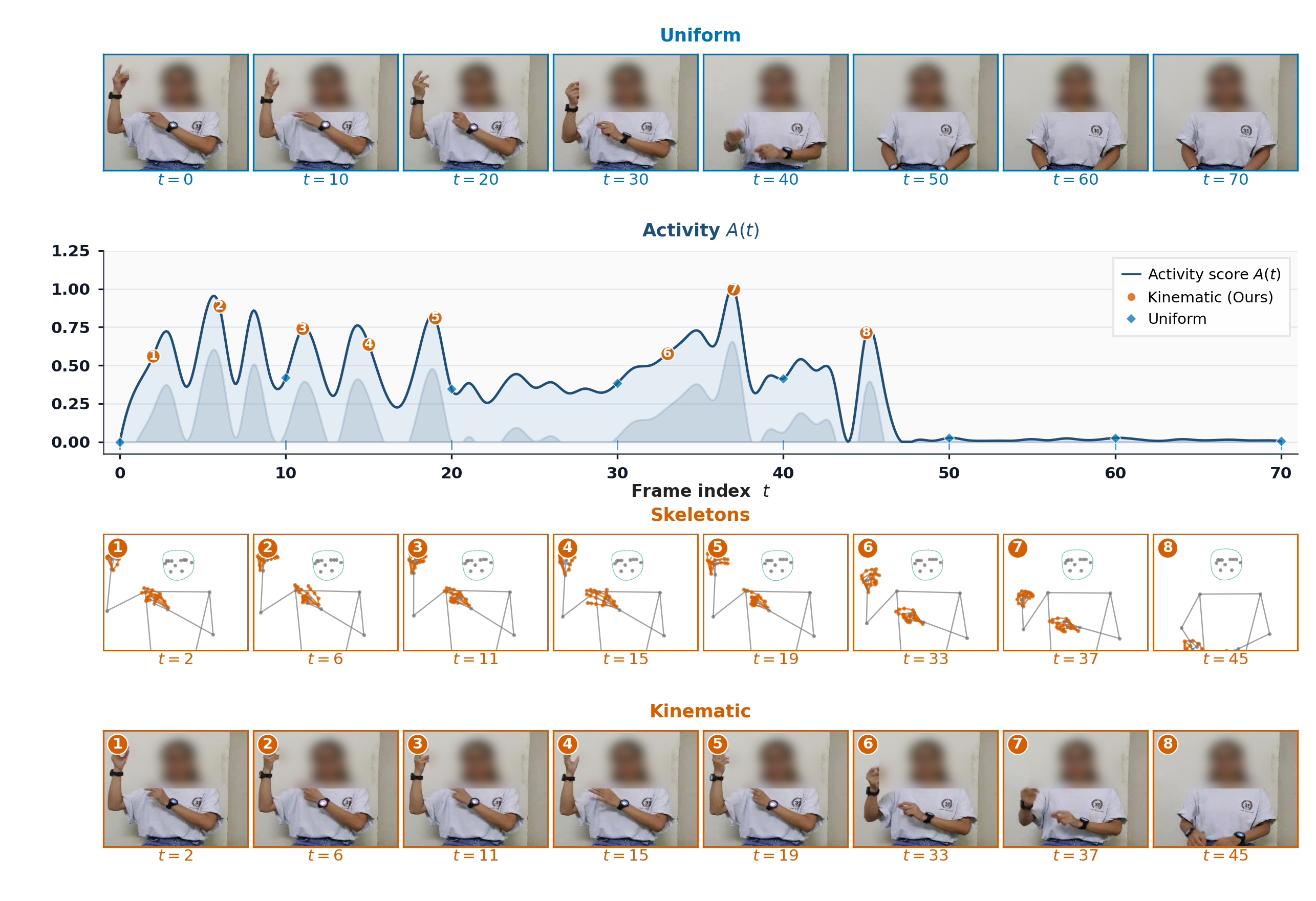}

    \captionof{figure}{
        Illustration of the proposed kinematic keyframe selection.
        Uniform sampling selects frames at fixed temporal intervals,
        while our method selects frames with high activity scores
        computed from hand, mouth, and facial motion.
    }
    \label{fig:kinematic_selection}
\end{minipage}
\par\medskip

We then select $F\ll T$ informative frames according to the motion intensity of
these groups. Let $p_j^t$ and $c_j^t$ denote the coordinate and confidence of
keypoint $j$ at frame $t$, respectively. The activity score of frame $t$ is
defined as
\begin{equation}
A(t)
=
\sum_{p\in\mathcal{P}}
\omega_p
\sum_{j\in\mathcal{V}_p^t}
\left\lVert
p_j^t-p_j^{t-1}
\right\rVert_2 ,
\label{eq:activity}
\end{equation}
where $\mathcal{V}_p^t=\{j\in\mathcal{V}_p\mid c_j^t>0,\ c_j^{t-1}>0\}$ is the
set of valid keypoints in group $p$ detected in two consecutive frames.
The coefficient $\omega_p$ is a motion-group weight that balances the
contribution of hand, mouth, and facial motion to the activity score.

Figure~\ref{fig:kinematic_selection} illustrates the proposed keyframe
selection process. Frames with larger activity scores are more likely to contain
important hand, mouth, or facial motion. We select the top-$F$ frames according
to $A(t)$ and restore their temporal order.

After kinematic selection, each support video $V^{S}_{c,k}$ and query video
$V^{Q}_{r}$ is represented by $F$ selected frames:
\[
V^{S}_{c,k}
=
[s^{c,k}_{1},\ldots,s^{c,k}_{F}],
\qquad
V^{Q}_{r}
=
[q^{r}_{1},\ldots,q^{r}_{F}].
\]

\noindent\emph{\textbf{Visual encoding.}}
The selected support and query frames are encoded by a visual encoder
$f_{\theta}(\cdot)$:
\begin{equation}
\resizebox{0.9\columnwidth}{!}{$
\displaystyle
S^{c,k}_{f}
=
[
f_{\theta}(s^{c,k}_{1}),\ldots,f_{\theta}(s^{c,k}_{F})
],
\qquad
Q^{r}_{f}
=
[
f_{\theta}(q^{r}_{1}),\ldots,f_{\theta}(q^{r}_{F})
]
$}
\label{eq:feature}
\end{equation}
where $S^{c,k}_{f}$ and $Q^{r}_{f}$ denote the frame-level support and query
features, respectively.
\subsection{Fragment-Temporal Mamba}
\label{sec:mamba}

Given a frame-level representation
$X_f\in\mathbb{R}^{F\times D}$, where $X_f$ denotes either
$S_f^{c,k}$ or $Q_f^r$, the Fragment-Temporal Mamba branch first
models local motion within temporal fragments and then captures
sequence-level dependencies over the reconstructed sequence. The
outputs obtained at different temporal granularities are subsequently
fused into a unified representation.

\noindent{\textbf{Fragment Mamba.}}
For each granularity $o\in\mathcal{O}$, the input sequence is divided
into $N_o=F/o$ non-overlapping temporal fragments:
\begin{equation}
X_i^{(o)}
=
\left[
x_{(i-1)o+1},
\ldots,
x_{io}
\right]
\in
\mathbb{R}^{o\times D},
\qquad
i=1,\ldots,N_o,
\label{eq:scale_partition}
\end{equation}
where $F$ is divisible by every $o\in\mathcal{O}$. Each fragment is
processed in its original chronological order:
\begin{equation}
H_i^{(o)}
=
\phi_{\mathrm{frag}}^{(o)}
\left(
X_i^{(o)}
\right),
\label{eq:fragment_mapping}
\end{equation}
where $\phi_{\mathrm{frag}}^{(o)}$ consists of LayerNorm, a Mamba-2
block~\citep{dao2024transformers}, and a linear layer. The same
transformation is applied to all fragments within granularity $o$,
whereas different granularities use independent parameters.

A residual projection produces the refined fragment:
\begin{equation}
E_i^{(o)}
=
X_i^{(o)}
+
\Pi_{\mathrm{frag}}^{(o)}
\left(
H_i^{(o)}
\right),
\label{eq:fragment_refinement}
\end{equation}
where $\Pi_{\mathrm{frag}}^{(o)}(\cdot)$ denotes a learnable
granularity-specific projection.

\noindent
\begin{minipage}{\columnwidth}
    \centering
    \includegraphics[
        width=\linewidth
    ]{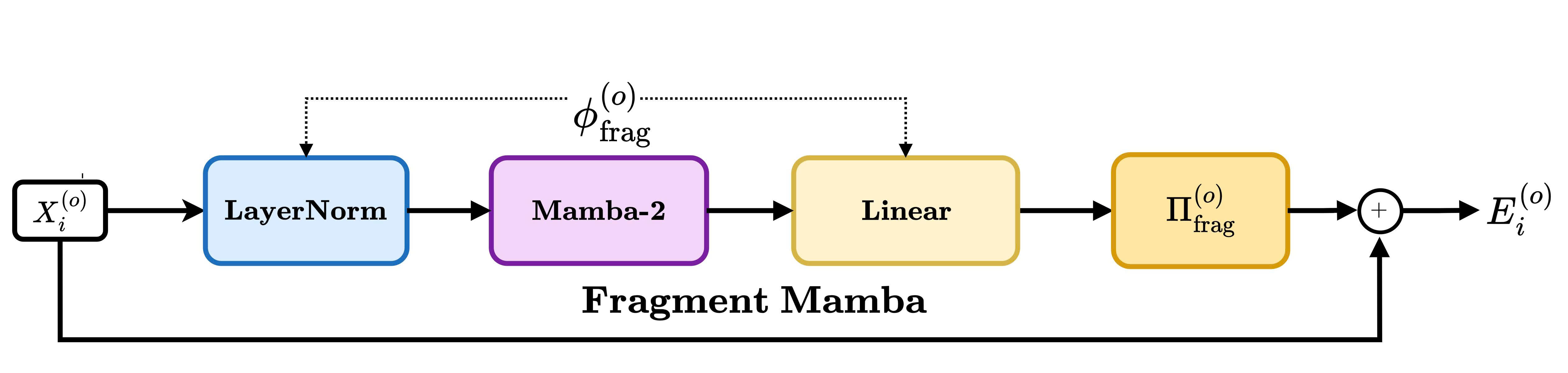}

    \captionof{figure}{
        Fragment Mamba at granularity $o$. Each fragment is processed
        by $\phi_{\mathrm{frag}}^{(o)}$ and combined with its projected
        response through a residual connection.
    }
    \label{fig:fragment_mamba}
\end{minipage}
\par\medskip

\noindent{\textbf{Temporal Mamba.}}
The refined fragments are concatenated to form the complete sequence:
\begin{equation}
E^{(o)}
=
\operatorname{Concat}_{t}
\left(
E_1^{(o)},
E_2^{(o)},
\ldots,
E_{N_o}^{(o)}
\right)
\in
\mathbb{R}^{F\times D},
\label{eq:temporal_concat}
\end{equation}
where $\operatorname{Concat}_{t}(\cdot)$ denotes temporal
concatenation. Sequence-level modeling is then performed as
\begin{equation}
U^{(o)}
=
\psi^{(o)}
\left(
E^{(o)}
\right)
\in
\mathbb{R}^{F\times D},
\label{eq:temporal_transformation}
\end{equation}
where $\psi^{(o)}$ consists of LayerNorm, a Mamba-2 block, and a
linear layer. Each granularity employs an independent
$\psi^{(o)}$.

The temporally enhanced sequence is obtained through a residual
projection:
\begin{equation}
\tilde{X}_{f,o}
=
E^{(o)}
+
\Pi_{\mathrm{temp}}^{(o)}
\left(
U^{(o)}
\right),
\label{eq:temporal_mapping}
\end{equation}
where $\Pi_{\mathrm{temp}}^{(o)}:
\mathbb{R}^{F\times D}\rightarrow\mathbb{R}^{F\times D}$ is
independently parameterized for each granularity and is distinct from
the linear layer within $\psi^{(o)}$.

\par\medskip
\noindent
\begin{minipage}{\columnwidth}
    \centering
    \includegraphics[
        width=\linewidth
    ]{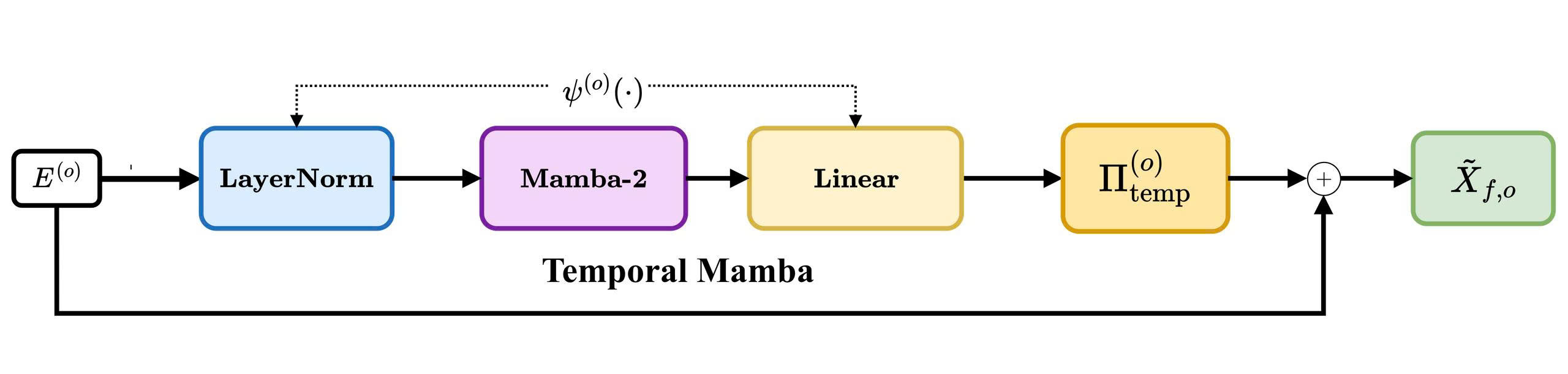}

    \captionof{figure}{
        Temporal Mamba at granularity $o$. The reconstructed sequence
        is processed by $\psi^{(o)}$ and combined with its projected
        response through a residual connection.
    }
    \label{fig:temporal_mamba}
\end{minipage}
\par\medskip
\noindent{\textbf{Competitive scale fusion.}}
To adaptively combine representations obtained at different temporal
granularities, we first construct a scale-specific context from the
temporally enhanced representation and the original frame-level
features:
\begin{equation}
M_o
=
\operatorname{Concat}_{c}
\left(
\tilde{X}_{f,o},
X_f
\right)
\in
\mathbb{R}^{F\times 2D},
\label{eq:scale_context}
\end{equation}
where $\operatorname{Concat}_{c}(\cdot)$ denotes feature-wise
concatenation.

A granularity-specific scoring function then produces an importance
score for each frame and feature dimension:
\begin{equation}
R_o
=
\operatorname{MLP}_{o}
\left(
M_o
\right)
\in
\mathbb{R}^{F\times D},
\label{eq:scale_score}
\end{equation}
where $\operatorname{MLP}_{o}(\cdot)$ maps
$\mathbb{R}^{F\times 2D}$ to $\mathbb{R}^{F\times D}$ and is
independently parameterized for each granularity.

The scores are jointly normalized across the granularity dimension:
\begin{equation}
\alpha_o
=
\frac{
\exp(R_o)
}{
\displaystyle
\sum_{j\in\mathcal{O}}
\exp(R_j)
},
\qquad
o\in\mathcal{O},
\label{eq:scale_attention}
\end{equation}
where $\alpha_o\in\mathbb{R}^{F\times D}$ is the normalized importance
of granularity $o$ and
$\sum_{o\in\mathcal{O}}\alpha_o=\mathbf{1}$.

Finally, the temporally enhanced representations are fused as
\begin{equation}
\hat{X}_{f}
=
\sum_{o\in\mathcal{O}}
\alpha_o
\odot
\tilde{X}_{f,o},
\label{eq:scale_fusion}
\end{equation}
where $\odot$ denotes element-wise multiplication and
$\hat{X}_{f}\in\mathbb{R}^{F\times D}$ is the final temporally enhanced
representation. Applying the Fragment-Temporal Mamba branch to the
support and query sequences produces $\hat{S}_f^{c,k}$ and
$\hat{Q}_f^r$, respectively.

\subsection{Text-Guided Contrastive Encoding}
\label{sec:contrastive}
We introduce
a text-guided contrastive objective to alleviate the weak supervision problem in
few-shot sign recognition. For each class $c$, its gloss is inserted into a text
prompt, e.g., ``A sign is \{gloss\}'', and encoded as a class-level text
embedding:
\begin{equation}
t^c=\phi_t(\operatorname{prompt}(c))
\label{eq:text_embedding}
\end{equation}
Here, $\phi_t(\cdot)$ denotes the text embedding function.

For each enhanced support or query sequence, we obtain its video embedding by
pooling and projection:
\begin{equation}
z_s^{c,k}=\phi_v(\operatorname{Pool}(\hat{S}^{c,k}_{f})),
\qquad
z_q^{r}=\phi_v(\operatorname{Pool}(\hat{Q}^{r}_{f})).
\label{eq:video_embedding}
\end{equation}
The text embedding of the corresponding class is treated as the positive sample,
while the text embeddings of the other episode classes are treated as negatives.
We compute two text-guided contrastive losses, one for support samples and one
for query samples:
\begin{equation}
\begin{aligned}
\mathcal{L}^{S}_{\mathrm{con}}
&=
-\frac{1}{NK}
\sum_{c=1}^{N}
\sum_{k=1}^{K}
\log
\frac{
\exp(\operatorname{sim}(z_s^{c,k},t^c)/\tau)
}{
\sum_{j=1}^{N}
\exp(\operatorname{sim}(z_s^{c,k},t^j)/\tau)
},\\
\mathcal{L}^{Q}_{\mathrm{con}}
&=
-\frac{1}{|\mathcal{Q}|}
\sum_{r=1}^{|\mathcal{Q}|}
\log
\frac{
\exp(\operatorname{sim}(z_q^{r},t^{y_r})/\tau)
}{
\sum_{j=1}^{N}
\exp(\operatorname{sim}(z_q^{r},t^j)/\tau)
}.
\end{aligned}
\label{eq:contrastive_losses}
\end{equation}
The final contrastive objective is
\begin{equation}
\mathcal{L}_{\mathrm{con}}
=
\mathcal{L}^{S}_{\mathrm{con}}
+
\mathcal{L}^{Q}_{\mathrm{con}}.
\label{eq:lcon}
\end{equation}
where $\operatorname{sim}(\cdot,\cdot)$ denotes cosine similarity and $\tau$ is
the temperature hyper-parameter.

\subsection{\textbf{Classification and Training Objective}}
\label{sec:classification_objective}

\noindent\emph{\textbf{Cosine-prototype classification.}}
The temporally enhanced support representations are aggregated to form
a prototype for each class:
\begin{equation}
P^{c}
=
\frac{1}{K}
\sum_{k=1}^{K}
\operatorname{Pool}
\left(
\hat{S}^{c,k}_{f}
\right),
\qquad
Q^{r}
=
\operatorname{Pool}
\left(
\hat{Q}^{r}_{f}
\right),
\label{eq:cosine_prototype}
\end{equation}
where $\operatorname{Pool}(\cdot)$ denotes temporal average pooling.

The similarity between query $r$ and class $c$ is measured using cosine
similarity:
\begin{equation}
s(r,c)
=
\operatorname{Cos}
\left(
Q^{r},
P^{c}
\right).
\label{eq:cosine_similarity}
\end{equation}

For each query $r$, the similarities to all episode classes are collected
as
\begin{equation}
s_r
=
\left[
s(r,1),\ldots,s(r,N)
\right]
\in\mathbb{R}^{N}.
\label{eq:similarity_vector}
\end{equation}
The corresponding class probabilities are obtained using the softmax
function:
\begin{equation}
p_r
=
\operatorname{Softmax}
\left(
s_r
\right).
\label{eq:class_probability}
\end{equation}

The episodic classification loss is defined as
\begin{equation}
\mathcal{L}_{\mathrm{ce}}
=
-\frac{1}{|\mathcal{Q}|}
\sum_{r=1}^{|\mathcal{Q}|}
\log p_r[y_r].
\label{eq:lce}
\end{equation}

During inference, each query is assigned to the class with the highest
cosine similarity:
\begin{equation}
\hat{y}^{r}
=
\operatorname*{arg\,max}_{c\in\{1,\ldots,N\}}
s(r,c).
\label{eq:predict}
\end{equation}

\noindent\emph{\textbf{Training objective.}}
The final objective combines episodic classification and text-guided
contrastive supervision:
\begin{equation}
\mathcal{L}_{\mathrm{total}}
=
\lambda_{\mathrm{ce}}\mathcal{L}_{\mathrm{ce}}
+
\lambda_{\mathrm{con}}\mathcal{L}_{\mathrm{con}}.
\label{eq:total}
\end{equation}

%% file: sections/experimental.tex
\section{Experiments}
\label{sec:sections/experimental}

\subsection{Experimental Setup}
\label{sec:experimental_setup}

\noindent\textbf{Datasets.}

\par\medskip
\noindent
\begin{minipage}{\columnwidth}
    \centering
    \includegraphics[
        width=1\linewidth
    ]{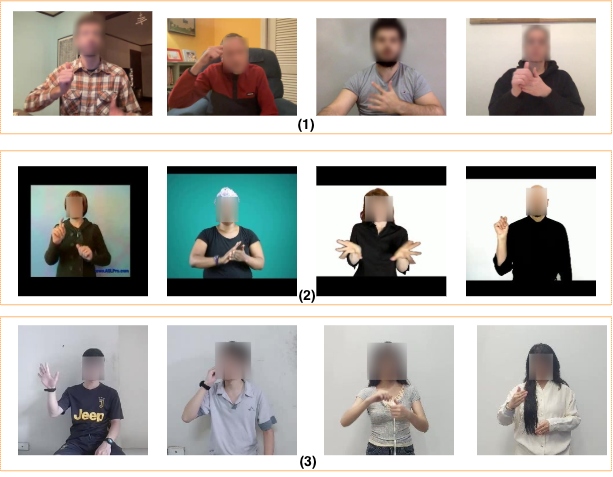}

    \captionof{figure}{
        Representative examples from the three sign language datasets used in
        this work: (1) ASL Citizen, (2) WLASL, and (3) VSL. The examples
        illustrate variations in signer appearance, pose, background, and
        recording conditions across datasets.
    }
    \label{fig:dataset_examples}
\end{minipage}
\par\medskip

We evaluate KiMamba-FS on three isolated sign language benchmarks that
differ in language, vocabulary size, and recording conditions
(Table~\ref{tab:datasets}). WLASL~\citep{li2020word} is a large-scale word-level
American Sign Language dataset of 2{,}000 glosses and about 21{,}000 videos
collected from web sources. ASL Citizen~\citep{desai2023asl} is a
community-sourced American Sign Language dataset recorded by Deaf and
hard-of-hearing contributors in everyday settings; we use a subset of 800 glosses
comprising about 24{,}000 videos. The original VSL data collection contains 100 Vietnamese
Sign Language glosses and 12{,}635 videos. The previous
CrossViViT study~\citep{chu2025cross} evaluated a 50-gloss
subset comprising 8{,}510 videos, whereas this work uses the
complete 100-gloss collection. This enables a broader
class-disjoint evaluation of few-shot recognition on a sign
language other than ASL. For each
dataset, the glosses are partitioned into training, validation, and test sets in
a $3{:}1{:}1$ ratio, so that the classes seen at test time never appear during
training. Representative examples from the three datasets are shown in
Fig.~\ref{fig:dataset_examples}.

\begin{table}[t]
\centering
\caption{
Statistics of the sign language datasets used in our experiments.}
\label{tab:datasets}

\footnotesize
\setlength{\tabcolsep}{5.5pt}
\renewcommand{\arraystretch}{1.42}
\setlength{\extrarowheight}{1.2pt}

\arrayrulecolor{black!70}

\begin{tabularx}{0.98\columnwidth}{
|>{\raggedright\arraybackslash}X
||>{\raggedright\arraybackslash}X
|>{\centering\arraybackslash}p{0.16\columnwidth}
|>{\centering\arraybackslash}p{0.19\columnwidth}|
}
\hline

\rowcolor{gray!18}
\textbf{Dataset}
&
\textbf{Language}
&
\textbf{Classes}
&
\textbf{Videos}
\\[3pt]

\hline

WLASL~\citep{li2020word}
&
American SL
&
2{,}000
&
$\sim$21{,}000
\\[3pt]

ASL Citizen~\citep{desai2023asl}
&
American SL
&
800
&
$\sim$24{,}000
\\[3pt]

VSL \citep{chu2025cross}
&
Vietnamese SL
&
100
&
12{,}635
\\[3pt]

\hline
\end{tabularx}

\arrayrulecolor{black}
\end{table}

\noindent\textbf{Evaluation protocol.}
We adopt the standard episodic protocol. Each $N$-way $K$-shot episode samples $N$
unseen classes with $K$ support videos and one query video per class. We evaluate each model over 10,000 randomly sampled test episodes
and report the mean classification accuracy with 95\% confidence
intervals.
\subsection{Implementation Details}
\label{sec:implementation_details}

\noindent\textbf{Configuration.}
Kinematic selection selects $F=16$ keyframes per video by default. Unless
otherwise specified, the motion-group weights in Eq.~\eqref{eq:activity} are set
to $(\omega_{\mathrm{hand}}, \omega_{\mathrm{mouth}}, \omega_{\mathrm{face}})$
= $(1,0.5,0.3)$. Frames are encoded by a frozen DINOv2 ViT-S/14
\citep{oquab2023dinov2} with register tokens ($D=384$), and the Mamba branch
operates at temporal scales $\mathcal{O}=\{2,4\}$. Sign glosses are encoded
by a frozen CLIP ViT-B/32 \citep{radford2021learning} text encoder; this branch
is used only during training and discarded at inference. The loss weights are
$\lambda_{\mathrm{ce}}=3.0$ and $\lambda_{\mathrm{con}}=1.0$.

\noindent\textbf{Training.}
The trainable components of KiMamba-FS are optimized episodically for
10{,}000 training episodes using SGD with a learning rate of $10^{-3}$,
momentum $0.9$, and weight decay $4\times10^{-4}$. We employ a
cosine-annealing learning-rate schedule and gradient clipping with a
maximum norm of $10$. The visual and text encoders remain frozen
throughout training.

\noindent\textbf{Hardware.}
All experiments are conducted on a workstation equipped with a single NVIDIA RTX
5090 GPU with 32\,GB of VRAM and 60\,GB of system RAM.

\subsection{Comparison with State-of-the-Art Methods}
\label{sec:sota_comparison}

\begin{table*}[t]
\centering
\caption{
Comparison with state-of-the-art methods across different datasets.
Results are reported as classification accuracy (\%).
RN50 denotes an ImageNet-pretrained ResNet-50, while DINOv2-S/14
denotes a DINOv2-pretrained ViT-S/14.
``--'' indicates that the result is unavailable for the corresponding setting.
}
\label{tab:sota_comparison}

\scriptsize
\setlength{\tabcolsep}{4.2pt}
\renewcommand{\arraystretch}{1.48}
\setlength{\extrarowheight}{1.5pt}

\arrayrulecolor{black!70}

\begin{tabularx}{\textwidth}{
|>{\raggedright\arraybackslash}p{0.105\textwidth}
||>{\centering\arraybackslash}p{0.09\textwidth}
|*{3}{>{\centering\arraybackslash}X}
|*{3}{>{\centering\arraybackslash}X}
|*{3}{>{\centering\arraybackslash}X}|
}
\hline

\rowcolor{gray!18}
&
&
\multicolumn{3}{c|}{\textbf{WLASL}}
&
\multicolumn{3}{c|}{\textbf{ASL Citizen}}
&
\multicolumn{3}{c|}{\textbf{VSL}}
\\[3pt]

\rowcolor{gray!18}
\multirow{-2}{*}{
    \centering\arraybackslash\textbf{Method}
}
&
\multirow{-2}{*}{
    \centering\arraybackslash\textbf{Backbone}
}
&
\makecell[c]{\textbf{3-way}\\\textbf{1-shot}}
&
\makecell[c]{\textbf{5-way}\\\textbf{1-shot}}
&
\makecell[c]{\textbf{7-way}\\\textbf{1-shot}}
&
\makecell[c]{\textbf{3-way}\\\textbf{1-shot}}
&
\makecell[c]{\textbf{5-way}\\\textbf{1-shot}}
&
\makecell[c]{\textbf{7-way}\\\textbf{1-shot}}
&
\makecell[c]{\textbf{3-way}\\\textbf{1-shot}}
&
\makecell[c]{\textbf{5-way}\\\textbf{1-shot}}
&
\makecell[c]{\textbf{7-way}\\\textbf{1-shot}}
\\[3pt]

\hline

MoLo~\citep{wang2023molo}
&
RN50
&
82.86 & 74.64 & 70.05
&
-- & -- & --
&
88.31 & 80.79 & 76.59
\\[3pt]

STRM~\citep{thatipelli2022spatio}
&
RN50
&
81.28 & 72.96 & 67.61
&
81.56 & 72.37 & 66.07
&
87.93 & 81.47 & 75.72
\\[3pt]

TRX~\citep{perrett2021temporal}
&
RN50
&
84.12 & 75.17 & 70.50
&
85.27 & 78.74 & 72.96
&
89.05 & 81.05 & 75.59
\\[3pt]

ProtoLP~\citep{zhu2023transductive}
&
RN50
&
82.23 & 73.14 & 67.87
&
81.53 & 72.92 & 66.00
&
88.77 & 81.21 & 74.96
\\[3pt]

HyRSM~\citep{wang2022hybrid}
&
RN50
&
80.67 & 70.00 & 64.40
&
-- & -- & --
&
86.75 & 80.04 & 74.67
\\[3pt]

Manta~\citep{huang2025manta}
&
RN50
&
83.40 & 74.77 & 70.39
&
85.21 & 77.94 & --
&
88.76 & 81.21 & 75.97
\\[3pt]

\hline


MoLo~\citep{wang2023molo}
&
DINOv2-S/14
&
84.59 & 76.47 & 71.35
&
85.43 & 78.67 & 75.22
&
90.77 & 81.64 & 77.13
\\[3pt]

TRX~\citep{perrett2021temporal}
&
DINOv2-S/14
&
86.05 & 76.12 & 71.30
&
87.22 & 80.67 & 74.73
&
91.12 & 83.27 & 76.59
\\[3pt]

\hline
\hline

\multirow{2}{*}{\textbf{Ours}}
&
RN50
&
85.43 & 76.55 & 71.67
&
86.77 & 79.76 & 74.47
&
91.13 & 82.76 & 77.69
\\[3pt]

&
DINOv2-S/14
&
\textbf{86.65}
&
\textbf{77.94}
&
\textbf{72.31}
&
\textbf{88.64}
&
\textbf{81.97}
&
\textbf{76.11}
&
\textbf{91.53}
&
\textbf{84.78}
&
\textbf{78.76}
\\[3pt]

\hline

\end{tabularx}
\arrayrulecolor{black}
\end{table*}

Table~\ref{tab:sota_comparison} compares KiMamba-FS with representative
few-shot recognition methods on WLASL~\citep{li2020word},
ASL Citizen~\citep{desai2023asl}, and VSL~\citep{chu2025cross}.
We conduct the comparison under two backbone settings. For methods with available implementations, we retrain the corresponding baselines using the same data splits and evaluation protocol. First, following
the conventional FSAR setting, all methods are evaluated using the same
ImageNet-pretrained ResNet-50~\citep{he2016deep} backbone for frame-level
feature extraction. Under this matched-backbone setting, KiMamba-FS
consistently achieves the best performance across all datasets and
evaluated $N$-way 1-shot configurations.

On WLASL, KiMamba-FS achieves accuracies of 85.43\%, 76.55\%, and
71.67\% under the 3-way, 5-way, and 7-way 1-shot settings, respectively,
outperforming the strongest baseline, TRX~\citep{perrett2021temporal},
by 1.31, 1.38, and 1.17 percentage points. A similar trend is
observed on ASL Citizen, where KiMamba-FS improves over TRX by 1.50,
1.02, and 1.51 percentage points across the corresponding settings.
On VSL, KiMamba-FS obtains 91.13\%, 82.76\%, and 77.69\%, exceeding
the strongest baseline in each setting by 2.08, 1.29, and 1.10
percentage points, respectively. These improvements are measured against
TRX for 3-way 1-shot, STRM~\citep{thatipelli2022spatio} for 5-way
1-shot, and MoLo~\citep{wang2023molo} for 7-way 1-shot.

To further control for the effect of a stronger visual representation,
we additionally re-train MoLo and TRX using the same frozen DINOv2
ViT-S/14~\citep{oquab2023dinov2} backbone and the same episodic training
and evaluation protocol as KiMamba-FS. This controlled comparison
allows the contribution of the proposed framework to be assessed
independently of the visual backbone. Under this setting, KiMamba-FS
again achieves the best performance in all nine evaluated configurations.
On WLASL, it improves over the strongest DINOv2-based baseline by
0.60, 1.47, and 0.96 percentage points under the 3-way, 5-way,
and 7-way 1-shot settings, respectively. On ASL Citizen, the
corresponding improvements are 1.42, 1.30, and 0.89 percentage
points, while on VSL the gains are 0.41, 1.51, and 1.63 percentage
points.

Notably, the improvement persists even when competing methods use the
same DINOv2 visual features, indicating that the performance gain cannot
be attributed solely to the stronger backbone. Instead, the results
support the effectiveness of jointly incorporating kinematic keyframe
selection, Fragment-Temporal Mamba modeling, and text-guided contrastive
supervision for few-shot sign language recognition.

\subsection{Ablation Study}
\label{sec:ablation}
We conduct comprehensive ablation experiments to evaluate the effectiveness of
each key component in KiMamba-FS. Unless otherwise specified, all ablation
variants use DINOv2 ViT-S/14 \citep{oquab2023dinov2} as the visual backbone and share the implementation
setting described in Section \ref{sec:implementation_details}, differing only in
the component under study.
\subsubsection{\textbf{Kinematic Keyframe Selection}}
\label{sec:ablation_keyframe}

\begin{table}[t]
\centering
\caption{
Effect of kinematic keyframe selection compared with uniform sampling.
Results are reported as classification accuracy (\%), and $\Delta$ denotes the
absolute improvement of kinematic selection over uniform sampling.
}
\label{tab:ablation_keyframe}

\footnotesize
\setlength{\tabcolsep}{5.2pt}
\renewcommand{\arraystretch}{1.38}
\setlength{\extrarowheight}{1.2pt}

\arrayrulecolor{black!70}

\resizebox{\columnwidth}{!}{%
\begin{tabular}{@{}l||l|c|c|c@{}}
\hline

\rowcolor{gray!18}
\textbf{Dataset}
&
\textbf{Setting}
&
\textbf{Uniform}
&
\textbf{Kinematic}
&
$\boldsymbol{\Delta}$
\\[2pt]

\hline

\multirow{4}{*}{\textbf{WLASL}}
& 3-way 1-shot
& 85.44$\pm$0.86
& \textbf{86.65$\pm$0.79}
& $+1.21$
\\[2pt]

& 3-way 3-shot
& 91.57$\pm$0.66
& \textbf{92.35$\pm$0.59}
& $+0.78$
\\[2pt]

& 5-way 1-shot
& 76.58$\pm$0.76
& \textbf{77.94$\pm$0.79}
& $+1.36$
\\[2pt]

& 5-way 5-shot
& 89.53$\pm$0.53
& \textbf{90.35$\pm$0.51}
& $+0.82$
\\[2pt]

\hline

\multirow{4}{*}{\textbf{ASL Citizen}}
& 3-way 1-shot
& 87.13$\pm$0.73
& \textbf{88.64$\pm$0.75}
& $+1.51$
\\[2pt]

& 3-way 3-shot
& 93.05$\pm$0.52
& \textbf{93.90$\pm$0.52}
& $+0.85$
\\[2pt]

& 5-way 1-shot
& 79.88$\pm$0.77
& \textbf{81.97$\pm$0.70}
& $+2.09$
\\[2pt]

& 5-way 5-shot
& 88.76$\pm$0.50
& \textbf{91.04$\pm$0.45}
& $+2.28$
\\[2pt]

\hline
\end{tabular}%
}

\arrayrulecolor{black}
\end{table}

As shown in Table \ref{tab:ablation_keyframe}, kinematic keyframe selection
consistently improves recognition accuracy across all settings on both
WLASL \citep{li2020word} and ASL Citizen~\citep{desai2023asl}. Compared with
uniform sampling, the gains on WLASL range from $0.78\%$ to $1.36\%$, while
the gains on ASL Citizen range from $0.85\%$ to $2.28\%$. These results
indicate that selecting frames based on hand, mouth, and facial motion provides
more informative temporal cues than fixed-interval sampling.

Figure~\ref{fig:kinematic_selection} further illustrates this effect. Uniform
sampling may include frames with weak motion or resting poses, especially when
important motion occurs within a short temporal segment. In contrast, the
proposed kinematic strategy selects frames with higher activity scores, where
hand, mouth, and facial movements are more salient.

\begin{table*}[t]
\centering
\caption{
Effect of text-guided contrastive learning (CL) across few-shot settings
(see Section~\ref{sec:ablation_contrastive}). Results are reported as accuracy
(\%), and $\Delta$ denotes the absolute improvement obtained by adding CL.
}
\label{tab:ablation_contrastive}

\small
\setlength{\tabcolsep}{5.0pt}
\renewcommand{\arraystretch}{1.42}
\setlength{\extrarowheight}{1.4pt}

\arrayrulecolor{black!70}

\begin{tabularx}{\textwidth}{
@{}
>{\raggedright\arraybackslash}p{0.13\textwidth}
||
>{\raggedright\arraybackslash}p{0.11\textwidth}
|
*{6}{>{\centering\arraybackslash}X}
@{}
}
\hline

\rowcolor{gray!18}
\textbf{Dataset}
&
\textbf{Variant}
&
\makecell[c]{\textbf{3-way}\\\textbf{1-shot}}
&
\makecell[c]{\textbf{3-way}\\\textbf{3-shot}}
&
\makecell[c]{\textbf{5-way}\\\textbf{1-shot}}
&
\makecell[c]{\textbf{5-way}\\\textbf{5-shot}}
&
\makecell[c]{\textbf{7-way}\\\textbf{1-shot}}
&
\makecell[c]{\textbf{10-way}\\\textbf{1-shot}}
\\[3pt]

\hline

\multirow{3}{*}{\textbf{WLASL}}
& w/o CL
& 85.48$\pm$0.64
& 91.97$\pm$0.77
& 76.79$\pm$0.53
& 89.63$\pm$0.63
& 71.47$\pm$0.82
& 65.10$\pm$0.70
\\[2pt]

& w/ CL
& \textbf{86.65$\pm$0.79}
& \textbf{92.35$\pm$0.59}
& \textbf{77.94$\pm$0.79}
& \textbf{90.35$\pm$0.51}
& \textbf{72.31$\pm$0.69}
& \textbf{66.12$\pm$0.61}
\\[2pt]

& $\boldsymbol{\Delta}$
& $+1.17$
& $+0.38$
& $+1.15$
& $+0.72$
& $+0.84$
& $+1.02$
\\[3pt]

\hline

\multirow{3}{*}{\textbf{ASL Citizen}}
& w/o CL
& 86.29$\pm$0.67
& 91.99$\pm$0.66
& 77.84$\pm$0.55
& 88.44$\pm$0.70
& 71.75$\pm$0.73
& 65.10$\pm$0.62
\\[2pt]

& w/ CL
& \textbf{88.64$\pm$0.75}
& \textbf{93.90$\pm$0.52}
& \textbf{81.97$\pm$0.70}
& \textbf{91.04$\pm$0.45}
& \textbf{76.11$\pm$0.64}
& \textbf{70.73$\pm$0.56}
\\[2pt]

& $\boldsymbol{\Delta}$
& $+2.35$
& $+1.91$
& $+4.13$
& $+2.60$
& $+4.36$
& $+5.63$
\\[3pt]

\hline

\multirow{3}{*}{\textbf{VSL}}
& w/o CL
& 90.66$\pm$0.69
& 93.98$\pm$0.66
& 84.24$\pm$0.82
& 90.79$\pm$0.57
& 77.65$\pm$0.69
& 72.25$\pm$0.62
\\[2pt]

& w/ CL
& \textbf{91.53$\pm$0.73}
& \textbf{94.98$\pm$0.52}
& \textbf{84.78$\pm$0.67}
& \textbf{92.20$\pm$0.43}
& \textbf{78.76$\pm$0.68}
& \textbf{72.73$\pm$0.54}
\\[2pt]

& $\boldsymbol{\Delta}$
& $+0.87$
& $+1.00$
& $+0.54$
& $+1.41$
& $+1.11$
& $+0.48$
\\[3pt]

\hline
\end{tabularx}

\arrayrulecolor{black}
\end{table*}

\subsubsection{\textbf{Text-Guided Contrastive Learning}}
\label{sec:ablation_contrastive}

As shown in Table~\ref{tab:ablation_contrastive}, text-guided contrastive
learning consistently improves recognition accuracy across all datasets and
evaluation settings. Compared with the variant without contrastive learning, the
gains range from $0.38\%$ to $1.17\%$ on WLASL and from $0.48\%$ to
$1.41\%$ on VSL. These improvements indicate that gloss-level semantic
supervision provides a complementary training signal to visual prototype
learning.

The improvement is more pronounced in the 1-shot settings, where each unseen
class is represented by only one support example. In this case, the class
prototype is more sensitive to signer variation, viewpoint changes, and
incomplete motion patterns. By aligning video representations with gloss
embeddings, the contrastive objective encourages a more structured embedding
space and improves prototype-query matching under limited supervision.

The largest gains are observed on ASL Citizen, especially in high-way 1-shot
settings. Text-guided contrastive learning improves accuracy by $4.36\%$ in
the 7-way 1-shot setting and by $5.63\%$ in the 10-way 1-shot setting. This
suggests that semantic supervision becomes more beneficial as the number of
candidate classes increases. The embedding visualization in
Fig.~\ref{fig:tsne_contrastive} is consistent with this trend, where the
contrastive objective yields more compact intra-class clusters and clearer
inter-class separation.

\subsubsection{\textbf{Fragment-Temporal Mamba}}
\label{sec:ablation_fragment_temporal}

\begin{table}[t]
\centering
\caption{
Ablation study of the Fragment Mamba and Temporal Mamba components
on WLASL and ASL Citizen. Results are reported as classification
accuracy (\%). The best result in each setting is highlighted in bold.
}
\label{tab:ablation_fragment_temporal}

\footnotesize
\setlength{\tabcolsep}{3pt}
\renewcommand{\arraystretch}{1.28}
\setlength{\extrarowheight}{1.0pt}
\arrayrulecolor{black!70}

\begin{tabularx}{0.98\columnwidth}{
|>{\centering\arraybackslash}p{0.175\columnwidth}
|>{\centering\arraybackslash}p{0.175\columnwidth}
||>{\centering\arraybackslash}X
|>{\centering\arraybackslash}X
||>{\centering\arraybackslash}X
|>{\centering\arraybackslash}X|
}
\hline

\rowcolor{gray!18}
&
&
\multicolumn{2}{c||}{\textbf{WLASL}}
&
\multicolumn{2}{c|}{\textbf{ASL Citizen}}
\\[2pt]

\rowcolor{gray!18}
\multirow{-2}{*}{\makecell[c]{\textbf{Fragment}\\\textbf{Mamba}}}
&
\multirow{-2}{*}{\makecell[c]{\textbf{Temporal}\\\textbf{Mamba}}}
&
\makecell[c]{\textbf{3-way}\\\textbf{1-shot}}
&
\makecell[c]{\textbf{5-way}\\\textbf{1-shot}}
&
\makecell[c]{\textbf{3-way}\\\textbf{1-shot}}
&
\makecell[c]{\textbf{5-way}\\\textbf{1-shot}}
\\[3pt]

\hline

$\checkmark$
&
&
81.19
&
69.42
&
83.83
&
75.02
\\[3pt]

&
$\checkmark$
&
86.10
&
77.40
&
87.35
&
81.35
\\[3pt]

$\checkmark$
&
$\checkmark$
&
\textbf{86.65}
&
\textbf{77.94}
&
\textbf{88.64}
&
\textbf{81.97}
\\[3pt]

\hline
\end{tabularx}

\arrayrulecolor{black}
\end{table}

We evaluate the contribution of the two temporal modeling stages in
the proposed Fragment-Temporal Mamba module. As shown in
Table~\ref{tab:ablation_fragment_temporal}, Fragment Mamba and
Temporal Mamba are first evaluated independently and then combined
to assess their complementary roles in temporal representation learning.

Using Fragment Mamba alone achieves accuracies of 81.19\% and 69.42\%
on WLASL under the 3-way 1-shot and 5-way 1-shot settings,
respectively. In comparison, Temporal Mamba alone achieves 86.10\%
and 77.40\%, indicating that sequence-level aggregation provides a
stronger individual contribution when used without local fragment
refinement. Combining the two stages further improves the performance
to 86.65\% and 77.94\%, corresponding to gains of 5.46 and 8.52
percentage points over Fragment Mamba alone and 0.55 and 0.54
percentage points over Temporal Mamba alone, respectively.

A consistent trend is observed on ASL Citizen. Fragment Mamba alone
achieves 83.83\% and 75.02\%, whereas Temporal Mamba alone reaches
87.35\% and 81.35\% under the 3-way 1-shot and 5-way 1-shot settings.
The complete Fragment-Temporal Mamba configuration further improves
the results to 88.64\% and 81.97\%. Compared with Fragment Mamba alone,
the full configuration provides gains of 4.81 and 6.95 percentage
points, while improvements of 1.29 and 0.62 percentage points are
obtained over Temporal Mamba alone.

These results demonstrate that the two stages serve complementary
functions. Fragment Mamba focuses on short-range motion evolution
within non-overlapping temporal groups, whereas Temporal Mamba models
dependencies over the reconstructed sequence. Although sequence-level
modeling provides the larger individual contribution, local refinement
consistently improves the final representation when incorporated before
Temporal Mamba. The complete design therefore provides a more effective
local-to-sequence temporal representation than either stage used
independently.

\subsubsection{\textbf{Effect of prototype matching functions.}}

\begin{table}[t]
\centering
\caption{
Effect of different prototype matching functions on WLASL and VSL.
Results are reported as classification accuracy (\%). The best result
in each setting is highlighted in bold.
}
\label{tab:matching_functions}

\footnotesize
\setlength{\tabcolsep}{3.8pt}
\renewcommand{\arraystretch}{1.35}
\setlength{\extrarowheight}{1.2pt}

\arrayrulecolor{black!70}

\begin{tabularx}{\columnwidth}{
|>{\centering\arraybackslash}p{0.26\columnwidth}
||>{\centering\arraybackslash}X
|>{\centering\arraybackslash}X
||>{\centering\arraybackslash}X
|>{\centering\arraybackslash}X|
}
\hline

\rowcolor{gray!18}
&
\multicolumn{2}{c||}{\textbf{WLASL}}
&
\multicolumn{2}{c|}{\textbf{VSL}}
\\[2pt]

\rowcolor{gray!18}
\multirow{-2}{*}{
    \cellcolor{gray!18}
    \makecell[c]{\textbf{Matching}\\\textbf{function}}
}
&
\makecell[c]{\textbf{3-way}\\\textbf{1-shot}}
&
\makecell[c]{\textbf{5-way}\\\textbf{1-shot}}
&
\makecell[c]{\textbf{3-way}\\\textbf{1-shot}}
&
\makecell[c]{\textbf{5-way}\\\textbf{1-shot}}
\\[3pt]

\hline

Euclidean
&
85.27
&
76.53
&
90.34
&
83.90
\\[3pt]

Manhattan
&
84.49
&
75.54
&
89.77
&
82.79
\\[3pt]
Cosine similarity
&
\textbf{86.65}
&
\textbf{77.94}
&
\textbf{91.53}
&
\textbf{84.78}
\\[3pt]

\hline
\end{tabularx}

\arrayrulecolor{black}
\end{table}
As shown in Table~\ref{tab:matching_functions}, cosine similarity
consistently outperforms Euclidean and Manhattan distances across all
datasets and evaluation settings. Compared with Euclidean distance, it
improves accuracy by 1.38 and 1.41 percentage points on WLASL, and by
1.19 and 0.88 percentage points on VSL under the 3-way and 5-way
1-shot settings, respectively. By focusing on feature direction rather
than magnitude, cosine similarity is less sensitive to variations in
representation scale and is well aligned with the embedding space
learned through text-guided contrastive supervision. We therefore adopt
cosine similarity as the prototype matching function.

\subsubsection{\textbf{Temporal Scales}}
\label{sec:ablation_scales}
We investigate the effect of the temporal scale set $\mathcal{O}$,
where each $o$ specifies the fragment length used by Fragment Mamba.
The results are reported in Table~\ref{tab:ablation_scales}.
\begin{table}[t]
\centering
\caption{
Effect of temporal scales $\mathcal{O}$ defined in Eq.~\eqref{eq:scale_partition}.
Results are reported as classification accuracy (\%). Bold indicates the best
result, and ``--'' denotes an unevaluated configuration.
}
\label{tab:ablation_scales}

\footnotesize
\setlength{\tabcolsep}{4.5pt}
\renewcommand{\arraystretch}{1.35}
\setlength{\extrarowheight}{1.2pt}

\arrayrulecolor{black!70}

\begin{tabularx}{0.98\columnwidth}{
|>{\centering\arraybackslash}p{0.16\columnwidth}
||>{\centering\arraybackslash}X
|>{\centering\arraybackslash}X
|>{\centering\arraybackslash}X
|>{\centering\arraybackslash}X|
}
\hline

\rowcolor{gray!18}
&
\multicolumn{2}{c|}{\textbf{WLASL}}
&
\multicolumn{2}{c|}{\textbf{ASL Citizen}}
\\[2pt]

\rowcolor{gray!18}
\multirow{-2}{*}{\makecell[c]{\textbf{Scale}\\$\boldsymbol{\mathcal{O}}$}}
&
\makecell[c]{\textbf{3-way}\\\textbf{1-shot}}
&
\makecell[c]{\textbf{5-way}\\\textbf{1-shot}}
&
\makecell[c]{\textbf{3-way}\\\textbf{1-shot}}
&
\makecell[c]{\textbf{5-way}\\\textbf{1-shot}}
\\[3pt]

\hline

$\{1\}$ & 82.38 & 72.65 & 84.32 & 76.45 \\[2pt]
$\{2\}$ & 84.61 & 76.04 & 86.85 & 80.22 \\[2pt]
$\{4\}$ & 85.42 & 76.26 & 86.94 & 80.19 \\[2pt]
$\{8\}$ & 85.75 & 76.53 & 87.08 & 80.82 \\[3pt]

\hline

$\{1,2\}$ & 85.22 & 75.57 & 87.81 & -- \\[2pt]
$\{1,4\}$ & 85.41 & 76.32 & 87.89 & 80.04 \\[2pt]
$\{2,4\}$ & \textbf{86.65} & \textbf{77.94} & \textbf{88.64} & \textbf{81.97} \\[3pt]

\hline

$\{1,2,4\}$ & 85.68 & 76.81 & -- & -- \\[2pt]
$\{1,2,4,8\}$ & 86.35 & 77.21 & 88.28 & 81.67 \\[3pt]

\hline
\end{tabularx}

\arrayrulecolor{black}
\end{table}
As shown in Table~\ref{tab:ablation_scales}, combining temporal scales
generally outperforms using a single fragment length. The configuration
$\mathcal{O}=\{2,4\}$ achieves the best performance across all four
settings, improving over the strongest single-scale configuration
$\mathcal{O}=\{8\}$ by 0.90--1.56 percentage points. Adding finer or
coarser scales does not provide further gains, suggesting that these
representations may introduce redundant temporal information.
Therefore, we use $\mathcal{O}=\{2,4\}$ as the default configuration.

\subsubsection{Scale Fusion Strategies}

\begin{table}[t]
\centering
\caption{
Comparison of scale fusion strategies on VSL using
$\mathcal{O}=\{2,4\}$.
Results are reported as classification accuracy (\%).
}

\label{tab:ablation_fusion}

\footnotesize

\setlength{\tabcolsep}{4.5pt}

\renewcommand{\arraystretch}{1.35}

\setlength{\extrarowheight}{1.2pt}

\arrayrulecolor{black!70}

\begin{tabularx}{0.98\columnwidth}{
|>{\hsize=1.6\hsize\raggedright\arraybackslash}X
||>{\hsize=0.7\hsize\centering\arraybackslash}X
|>{\hsize=0.7\hsize\centering\arraybackslash}X|
}

\hline

\rowcolor{gray!18}

\multicolumn{1}{|c||}{\textbf{Fusion}}
&
\makecell[c]{\textbf{3-way}\\\textbf{1-shot}}
&
\makecell[c]{\textbf{5-way}\\\textbf{1-shot}}
\\[3pt]

\hline

Mean
& 90.30 & 83.60 \\[2pt]

Concat. + MLP
& 90.60 & 84.20 \\[2pt]

Scalar Softmax
& 90.93 & 84.60 \\[3pt]

\hline

\textbf{Competitive Fusion (Ours)}
& \textbf{91.53}
& \textbf{84.78} \\[3pt]

\hline

\end{tabularx}

\arrayrulecolor{black}

\end{table}
Table~\ref{tab:ablation_fusion} compares different strategies for
aggregating temporal-scale representations. Competitive scale fusion
achieves the best performance, outperforming mean fusion and scalar
softmax fusion under both evaluation settings. These results indicate
that jointly normalized, feature-level scale weights provide more
effective aggregation than fixed averaging or scale-level weighting.
Therefore, we adopt competitive scale fusion in the final model.
\subsubsection{\textbf{Motion-Group Weights in Kinematic Selection}}
\label{sec:ablation_weights}

\begin{table}[t]
\centering
\caption{
Effect of motion-group weights in the activity score $A(t)$ on WLASL.
Results are reported as classification accuracy (\%).
}
\label{tab:ablation_weights}

\footnotesize
\setlength{\tabcolsep}{4.5pt}
\renewcommand{\arraystretch}{1.35}
\setlength{\extrarowheight}{1.2pt}

\arrayrulecolor{black!70}

\begin{tabularx}{0.98\columnwidth}{
|>{\centering\arraybackslash}X
|>{\centering\arraybackslash}X
|>{\centering\arraybackslash}X
||>{\centering\arraybackslash}X
|>{\centering\arraybackslash}X|
}
\hline

\rowcolor{gray!18}
\multicolumn{3}{|c||}{\textbf{Motion-Group Weights}}
&
\multicolumn{2}{c|}{\textbf{WLASL}}
\\[2pt]

\rowcolor{gray!18}
\textbf{$\omega_{\mathrm{hand}}$}
&
\textbf{$\omega_{\mathrm{mouth}}$}
&
\textbf{$\omega_{\mathrm{face}}$}
&
\makecell[c]{\textbf{3-way}\\\textbf{1-shot}}
&
\makecell[c]{\textbf{5-way}\\\textbf{1-shot}}
\\[3pt]

\hline

1.0 & 0.0 & 0.0 & 85.06 & 76.66 \\[2pt]
0.0 & 1.0 & 0.0 & 85.01 & 76.15 \\[2pt]
0.0 & 0.0 & 1.0 & 84.37 & 76.02 \\[2pt]
1.0 & 1.0 & 1.0 & 85.65 & 77.07 \\[2pt]
0.5 & 1.0 & 1.0 & 84.59 & 76.83 \\[3pt]

\hline

\textbf{1.0} & \textbf{0.5} & \textbf{0.3}
& \textbf{86.65} & \textbf{77.94} \\[3pt]

\hline
\end{tabularx}

\arrayrulecolor{black}
\end{table}

\par\medskip
\noindent
\begin{minipage}{\columnwidth}
    \centering

    \captionof{table}{
        Effect of $\lambda_{\mathrm{ce}}$ in
        Eq.~\eqref{eq:total} on WLASL under the 3-way 1-shot
        setting. We fix $\lambda_{\mathrm{con}}=1.0$.
        Results are reported as classification accuracy (\%).
    }
    \label{tab:ablation_lambda_ce}

    \footnotesize
    \setlength{\tabcolsep}{4.5pt}
    \renewcommand{\arraystretch}{1.35}
    \setlength{\extrarowheight}{1.2pt}
    \arrayrulecolor{black!70}

    \begin{tabularx}{0.98\columnwidth}{
        |>{\centering\arraybackslash}p{0.18\columnwidth}
        ||>{\centering\arraybackslash}X
        |>{\centering\arraybackslash}X
        |>{\centering\arraybackslash}X
        |>{\centering\arraybackslash}X
        |>{\centering\arraybackslash}X|
    }
        \hline

        \rowcolor{gray!18}
        \textbf{$\lambda_{\mathrm{ce}}$}
        & \textbf{1}
        & \textbf{2}
        & \textbf{3}
        & \textbf{4}
        & \textbf{5}
        \\[3pt]

        \hline

        \textbf{Accuracy}
        & 85.27
        & 85.67
        & \textbf{86.65}
        & 85.97
        & 85.58
        \\[3pt]

        \hline
    \end{tabularx}

    \arrayrulecolor{black}
    \vspace{8pt}

    \includegraphics[
        width=\linewidth
    ]{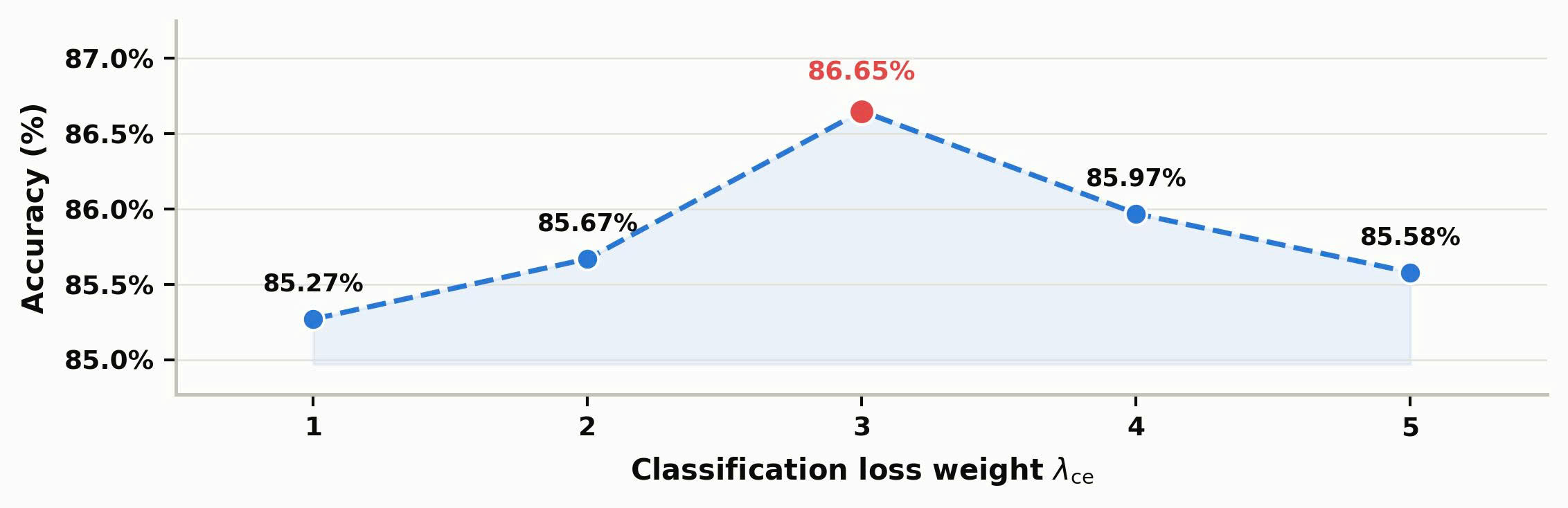}

    \captionof{figure}{
        Performance sensitivity to the classification loss weight
        $\lambda_{\mathrm{ce}}$ on WLASL under the 3-way 1-shot
        setting. The best result is achieved at
        $\lambda_{\mathrm{ce}}=3$.
    }
    \label{fig:lambda_ce_curve}

\end{minipage}
\par\medskip

We analyze the motion-group weights in the kinematic activity score defined in
Eq.~\eqref{eq:activity}. The weights
$\omega_{\mathrm{hand}}$, $\omega_{\mathrm{mouth}}$, and
$\omega_{\mathrm{face}}$ control the relative contributions of manual and
non-manual motion cues during keyframe selection. Table~\ref{tab:ablation_weights}
reports the results on WLASL under the 3-way 1-shot and 5-way 1-shot settings.

As shown in Table~\ref{tab:ablation_weights}, using each motion group alone
leads to lower accuracy than combining multiple groups. Using individual motion groups consistently performs worse than the
combined configuration, suggesting that manual and non-manual cues
provide complementary information for keyframe selection. Among the
single-group configurations, hand motion achieves the highest accuracy,
which supports assigning a larger weight to hand activity in the
combined formulation.

Compared with the balanced weighting setting $(1,1,1)$, the proposed weighting
$(\omega_{\mathrm{hand}},\omega_{\mathrm{mouth}},\omega_{\mathrm{face}})
=(1,0.5,0.3)$ further improves accuracy by 1.00\% and 0.87\% under the
3-way 1-shot and 5-way 1-shot settings, respectively. This suggests that mouth
and facial motion are useful, but they should be used as complementary cues
rather than equally weighted with hand motion. Therefore, we use $(1,0.5,0.3)$
as the default motion-group weighting scheme.

\subsubsection{\textbf{Hyperparameter Analysis}}
\label{sec:ablation_hyperparam}

\paragraph{\textbf{Loss weights.}}

As shown in Table~\ref{tab:ablation_lambda_ce} and
Fig.~\ref{fig:lambda_ce_curve}, performance is affected by the balance
between the cosine-prototype classification loss and the text-guided
contrastive loss. With $\lambda_{\mathrm{con}}$ fixed at $1.0$,
increasing $\lambda_{\mathrm{ce}}$ from $1$ to $3$ improves accuracy
from 85.27\% to 86.65\%, indicating that stronger episodic
classification supervision is beneficial when appropriately balanced
with text-guided representation learning. Further increasing
$\lambda_{\mathrm{ce}}$ to $4$ reduces accuracy to 85.97\%, suggesting
that excessive emphasis on classification limits the benefit of the
contrastive supervision. Based on the validation results, we set
$\lambda_{\mathrm{ce}}=3.0$ and $\lambda_{\mathrm{con}}=1.0$ as the
default loss weights.

\paragraph{\textbf{Number of keyframes.}}

\begin{table}[t]
\centering
\caption{
Effect of the number of selected keyframes. Results are reported as
classification accuracy (\%). The best result in each dataset and setting is
highlighted in bold.
}
\label{tab:keyframe_count}

\footnotesize
\setlength{\tabcolsep}{4.5pt}
\renewcommand{\arraystretch}{1.35}
\setlength{\extrarowheight}{1.2pt}

\arrayrulecolor{black!70}

\begin{tabularx}{0.98\columnwidth}{
|>{\centering\arraybackslash}p{0.15\columnwidth}
||>{\centering\arraybackslash}p{0.08\columnwidth}
|>{\centering\arraybackslash}X
|>{\centering\arraybackslash}X
|>{\centering\arraybackslash}X
|>{\centering\arraybackslash}X|
}
\hline

\rowcolor{gray!18}
\textbf{Dataset}
&
\textbf{$F$}
&
\makecell[c]{\textbf{3-way}\\\textbf{1-shot}}
&
\makecell[c]{\textbf{3-way}\\\textbf{3-shot}}
&
\makecell[c]{\textbf{5-way}\\\textbf{1-shot}}
&
\makecell[c]{\textbf{5-way}\\\textbf{5-shot}}
\\[3pt]

\hline

\multirow{5}{*}{WLASL}
& 8 & 82.64 & 89.81 & 73.33 & 86.46 \\[2pt]
& 16 & \textbf{86.65} & \textbf{92.35} & 77.94 & 90.35 \\[2pt]
& 20 & 86.23 & 91.79 & 78.59 & \textbf{90.36} \\[2pt]
& 24 & 86.58 & 92.23 & \textbf{79.32} & 90.16 \\[2pt]
& 28 & 85.42 & -- & 76.61 & -- \\[3pt]

\hline

\multirow{5}{*}{VSL}
& 8 & 90.14 & 94.04 & 83.28 & 91.21 \\[2pt]
& 16 & \textbf{91.53} & \textbf{94.98} & \textbf{84.78} & \textbf{92.20} \\[2pt]
& 20 & 91.49 & 93.58 & 83.72 & 90.06 \\[2pt]
& 24 & 88.93 & 92.76 & 81.97 & 87.67 \\[2pt]
& 28 & 86.77 & 89.63 & 80.79 & 85.79 \\[3pt]

\hline
\end{tabularx}

\arrayrulecolor{black}
\end{table}

We study the effect of the number of selected keyframes $F$, which controls the
trade-off between temporal coverage and inference cost. A small $F$ may discard
important motion cues, while a large $F$ may introduce redundant frames and
increase latency. Table~\ref{tab:keyframe_count} reports the quantitative
results on WLASL and VSL, and Fig.~\ref{fig:keyframe_count_tradeoff} visualizes
the accuracy--latency trade-off.

As shown in Table~\ref{tab:keyframe_count}, using only $F=8$ keyframes leads to
lower accuracy on both datasets, indicating that too few frames cannot fully
capture the temporal structure of a sign. Increasing $F$ to 16 consistently
improves performance and achieves the best results across all VSL settings. On
WLASL, larger values such as $F=20$ and $F=24$ slightly improve some settings,
but the gains are not consistent and remain relatively small.

Figure~\ref{fig:keyframe_count_tradeoff} further shows that increasing $F$
also increases inference latency. After $F=16$, the accuracy tends to saturate
or become unstable, while the inference cost continues to grow. Therefore, we
choose $F=16$ as the default setting, as it provides a strong and stable balance
between recognition accuracy and inference efficiency across datasets.

\paragraph{\textbf{Effect of temperature $\tau$.}}
We analyze the effect of the temperature parameter $\tau$ in the text-guided
contrastive loss. As shown in Table~\ref{tab:temperature_tau}, the model obtains
the best performance when $\tau=0.06$ on both 5-way 1-shot and 5-way 5-shot
settings. Smaller or larger values lead to lower accuracy, indicating that an
appropriate temperature is important for balancing the sharpness of video-text
contrastive supervision.

\par\medskip
\noindent
\begin{minipage}{\columnwidth}
    \centering

    \includegraphics[
        width=\linewidth
    ]{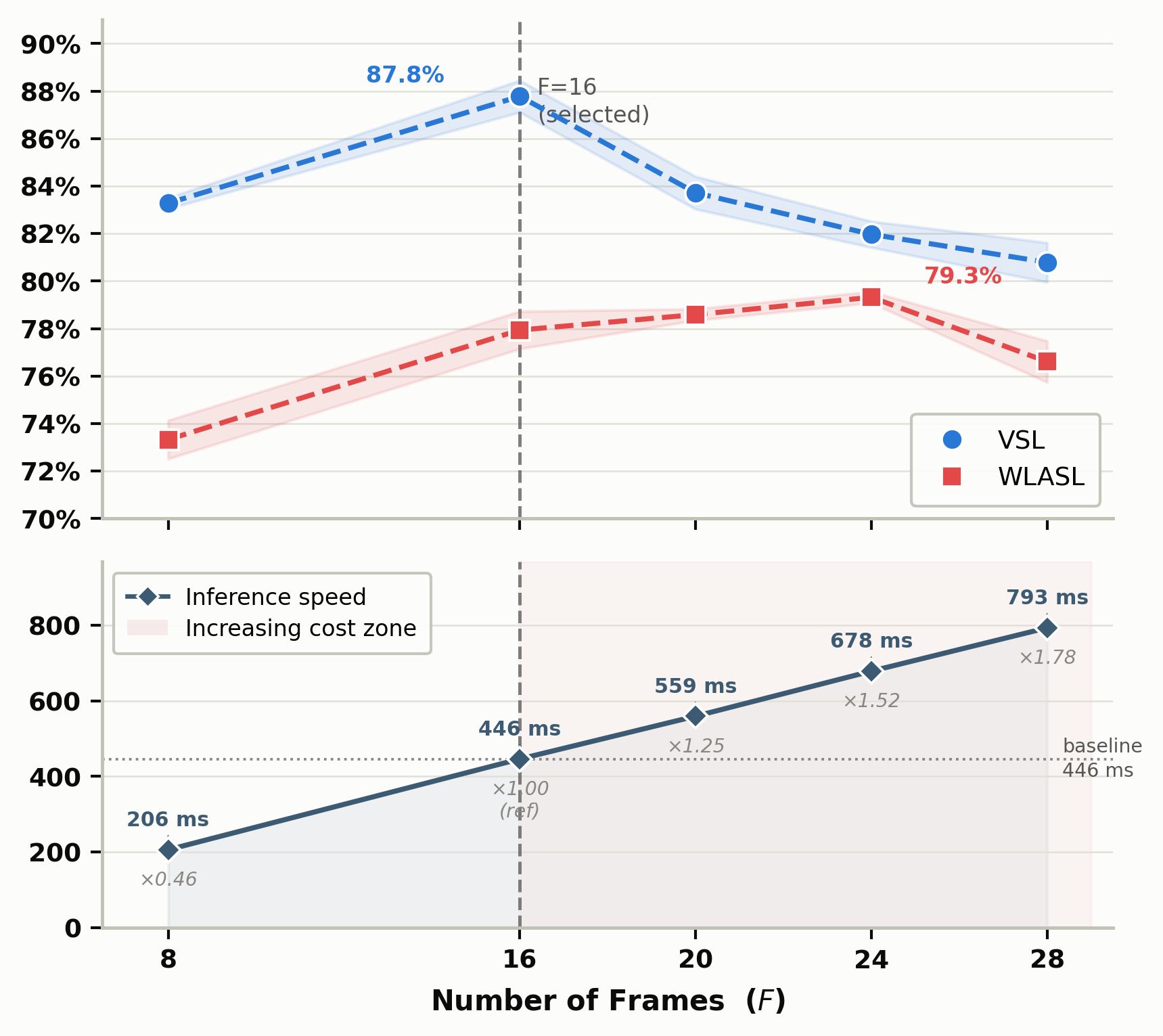}

    \captionof{figure}{
        Accuracy--latency trade-off with respect to the number of selected
        keyframes $F$. Increasing $F$ from 8 to 16 substantially improves
        recognition accuracy, while further increasing $F$ brings limited
        or inconsistent gains but increases inference latency. We therefore
        use $F=16$ as the default setting.
    }
    \label{fig:keyframe_count_tradeoff}
\end{minipage}
\par\medskip

\begin{table}[t]
\centering
\caption{
Effect of the temperature parameter $\tau$ in the text-guided contrastive loss
on VSL. Results are reported as classification accuracy (\%). The best result
in each setting is highlighted in bold.
}
\label{tab:temperature_tau}

\scriptsize
\setlength{\tabcolsep}{5.5pt}
\renewcommand{\arraystretch}{1.22}
\setlength{\extrarowheight}{0.5pt}

\arrayrulecolor{black!70}

\begin{tabularx}{0.85\columnwidth}{
|>{\centering\arraybackslash}p{0.16\columnwidth}
||>{\centering\arraybackslash}X
|>{\centering\arraybackslash}X|
}
\hline

\rowcolor{gray!18}
&
\multicolumn{2}{c|}{\textbf{VSL}}
\\[2pt]

\rowcolor{gray!18}
$\boldsymbol{\tau}$
&
\makecell[c]{\textbf{5-way}\\\textbf{1-shot}}
&
\makecell[c]{\textbf{5-way}\\\textbf{5-shot}}
\\[2pt]

\hline

$0.02$ & 83.26 & 91.11 \\
$0.04$ & 83.57 & 91.68 \\
$0.06$ & \textbf{84.78} & \textbf{92.20} \\
$0.07$ & 84.03 & 91.84 \\
$0.09$ & 84.35 & 91.73 \\
$0.10$ & 83.80 & 91.50 \\

\hline
\end{tabularx}

\arrayrulecolor{black}
\end{table}

\subsection{Qualitative Analysis}
\label{sec:qualitative_analysis}

\subsubsection{Visualization Results}
\label{sec:visualization_results}

\begin{figure*}[!t]
    \centering

    \begin{minipage}[t]{0.48\textwidth}
        \centering
        \includegraphics[
            width=\linewidth,
            height=5cm,
            keepaspectratio
        ]{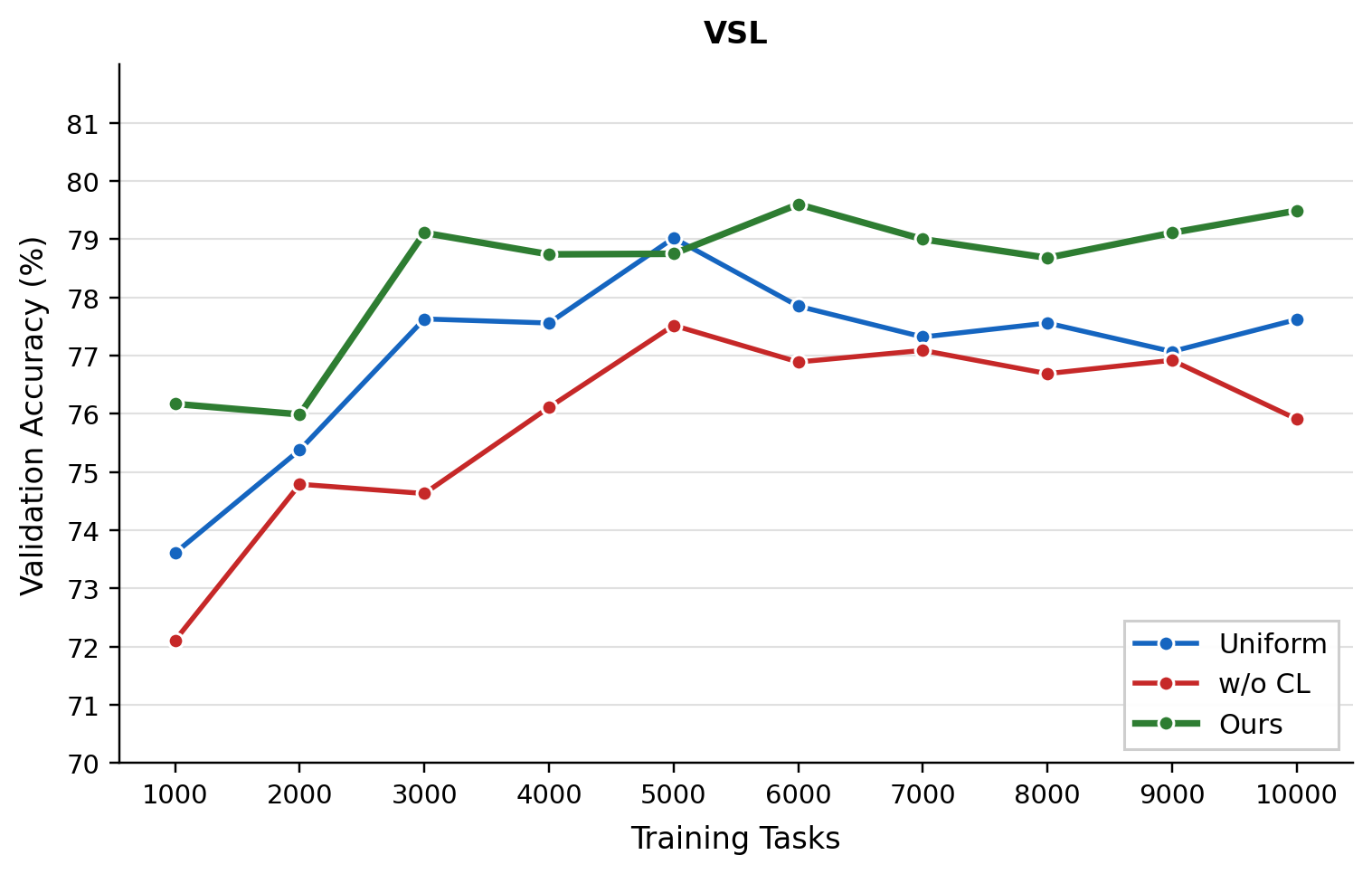}

        \smallskip
        {\small (a) Training curve on VSL}
    \end{minipage}
    \hfill
    \begin{minipage}[t]{0.48\textwidth}
        \centering
        \includegraphics[
            width=\linewidth,
            height=5cm,
            keepaspectratio
        ]{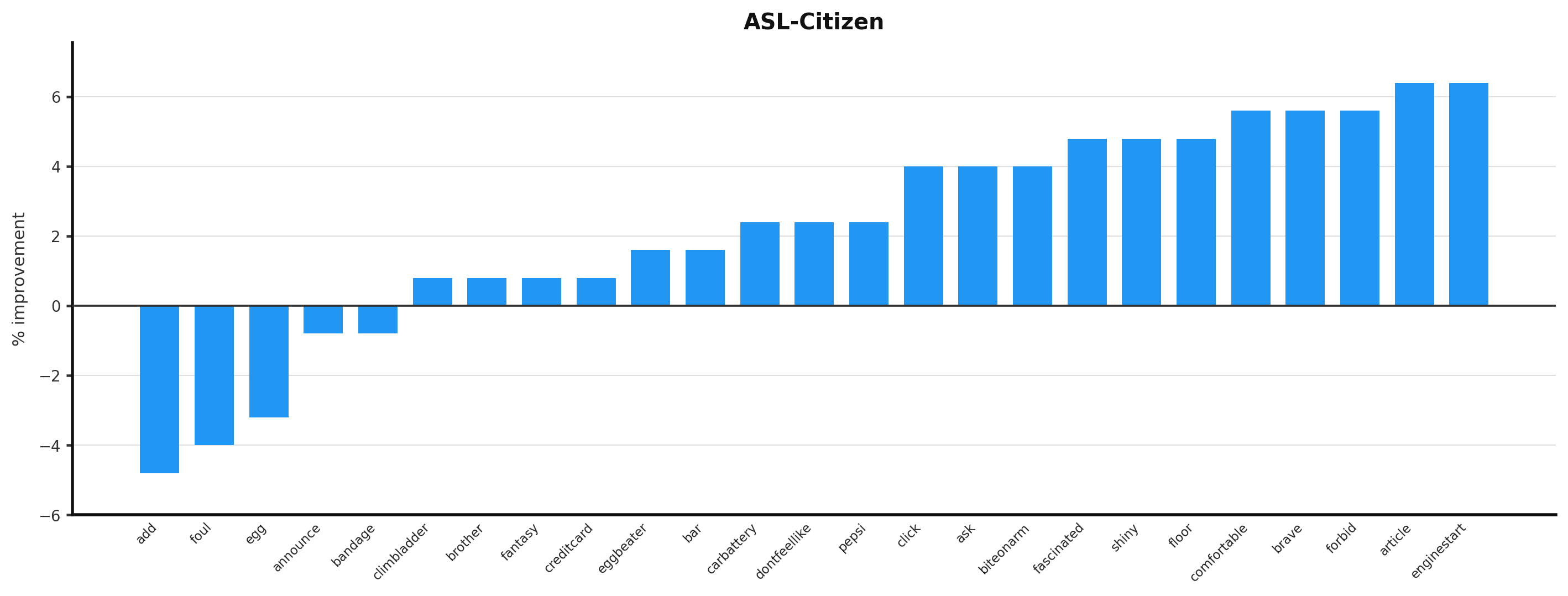}

        \smallskip
        {\small (b) Per-class improvement on ASL Citizen}
    \end{minipage}

    \caption{
    Visualization results of the proposed method.
    (a) Validation accuracy on VSL during training. The full model achieves
    higher and more stable validation accuracy than uniform sampling and the
    variant without text-guided contrastive learning.
    (b)  Per-class improvement on ASL Citizen compared with uniform sampling.
Positive values indicate performance gains over uniform sampling, while
negative values indicate classes where the improvement is limited or
uniform sampling performs better.
    }
    \label{fig:visualization_results}
\end{figure*}

Figure~\ref{fig:visualization_results} presents additional visualization results
to analyze the training behavior and class-level performance of the proposed
method. Figure~\ref{fig:visualization_results}(a) shows the validation accuracy
on VSL during training. Compared with uniform sampling and the variant without
text-guided contrastive learning, the full model achieves higher validation
accuracy across most training stages and remains more stable after convergence.
This suggests that kinematic keyframe selection and text-guided contrastive
supervision provide complementary benefits during training.

Figure~\ref{fig:visualization_results}(b) reports the per-class improvement on
ASL Citizen compared with uniform sampling. The proposed kinematic selection
achieves positive gains for most classes, showing that its benefit is not limited
to the average accuracy but is also reflected at the class level. This result
indicates that selecting frames according to hand, mouth, and facial motion can
provide more informative visual evidence than fixed-interval sampling for a wide
range of signs

\subsubsection{\textbf{Representation visualization.}}
\par\medskip
\noindent
\begin{minipage}{\columnwidth}
    \centering

    \includegraphics[
        width=\linewidth
    ]{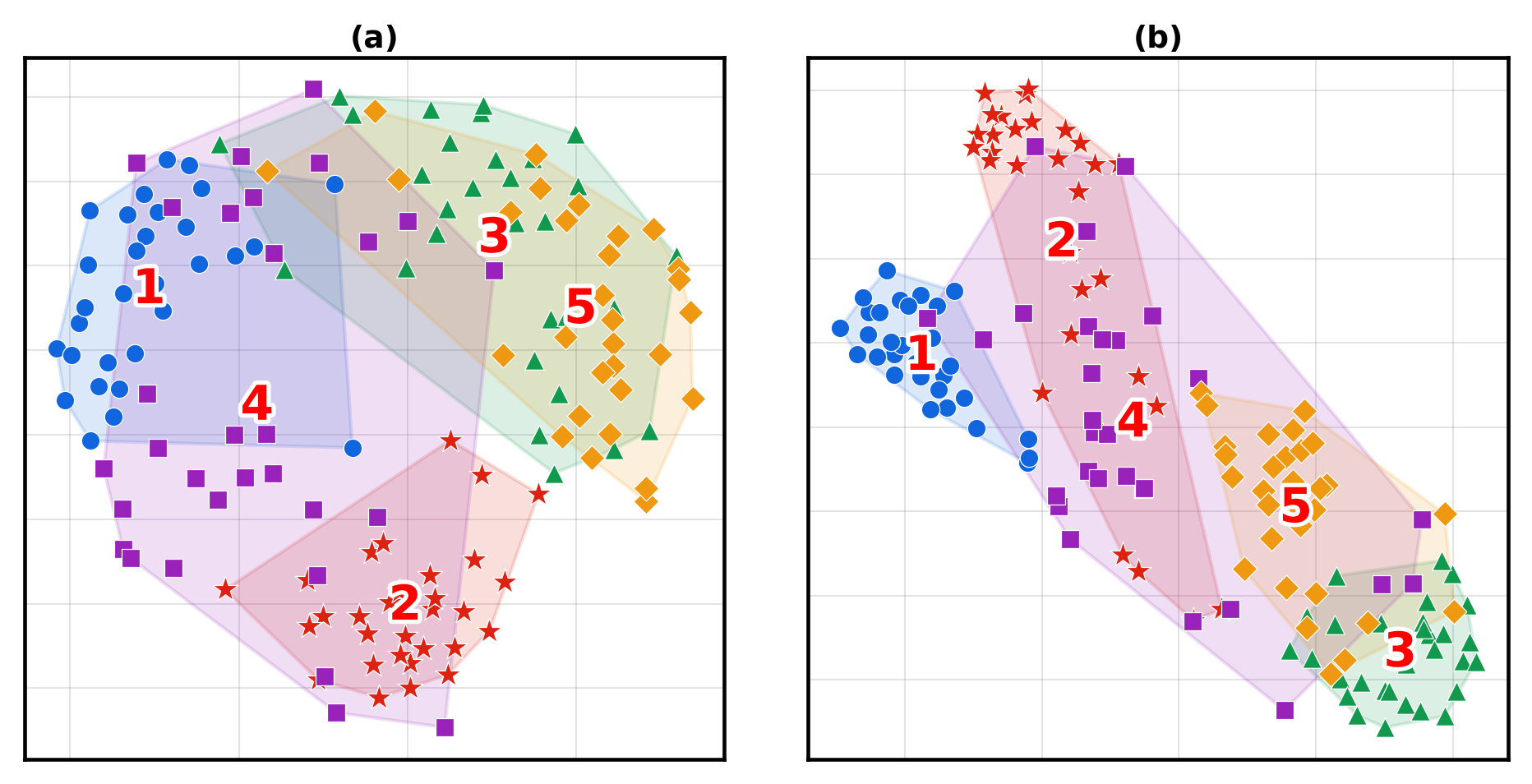}

    \captionof{figure}{
        t-SNE visualization of video representations with and without
        text-guided contrastive learning. Gloss-guided supervision produces
        more compact intra-class clusters and clearer inter-class separation.
    }
    \label{fig:tsne_contrastive}
\end{minipage}
\par\medskip
To qualitatively analyze the effect of text-guided contrastive learning, we
visualize the learned video representations using t-SNE in
Fig.~\ref{fig:tsne_contrastive}. The visualization compares the representation
space learned with and without gloss-guided contrastive supervision.

Without text-guided contrastive learning, embeddings from different sign classes
are more dispersed and partially overlapped, suggesting that visual supervision
alone may be insufficient to separate signs with similar appearance or temporal
motion patterns. With text-guided contrastive learning, samples from the same
class form more compact clusters, while different classes show clearer
separation. This indicates that gloss-guided supervision helps structure the
video representation space by aligning video representations with their
corresponding sign gloss embeddings.

\subsection{Memory Efficiency and Scalability}
Figure~\ref{fig:memory_scalability} compares the peak GPU memory
consumption of different methods as the number of sampled frames
increases. KiMamba-FS consistently exhibits a smaller memory footprint
than the compared methods. Moreover, it remains executable with longer
input sequences under the same hardware setting, whereas several
baselines encounter out-of-memory limitations. These results demonstrate
the favorable memory efficiency and input-length scalability of
KiMamba-FS.

\par\medskip
\noindent
\begin{minipage}{\columnwidth}
    \centering

    \includegraphics[
        width=\linewidth
    ]{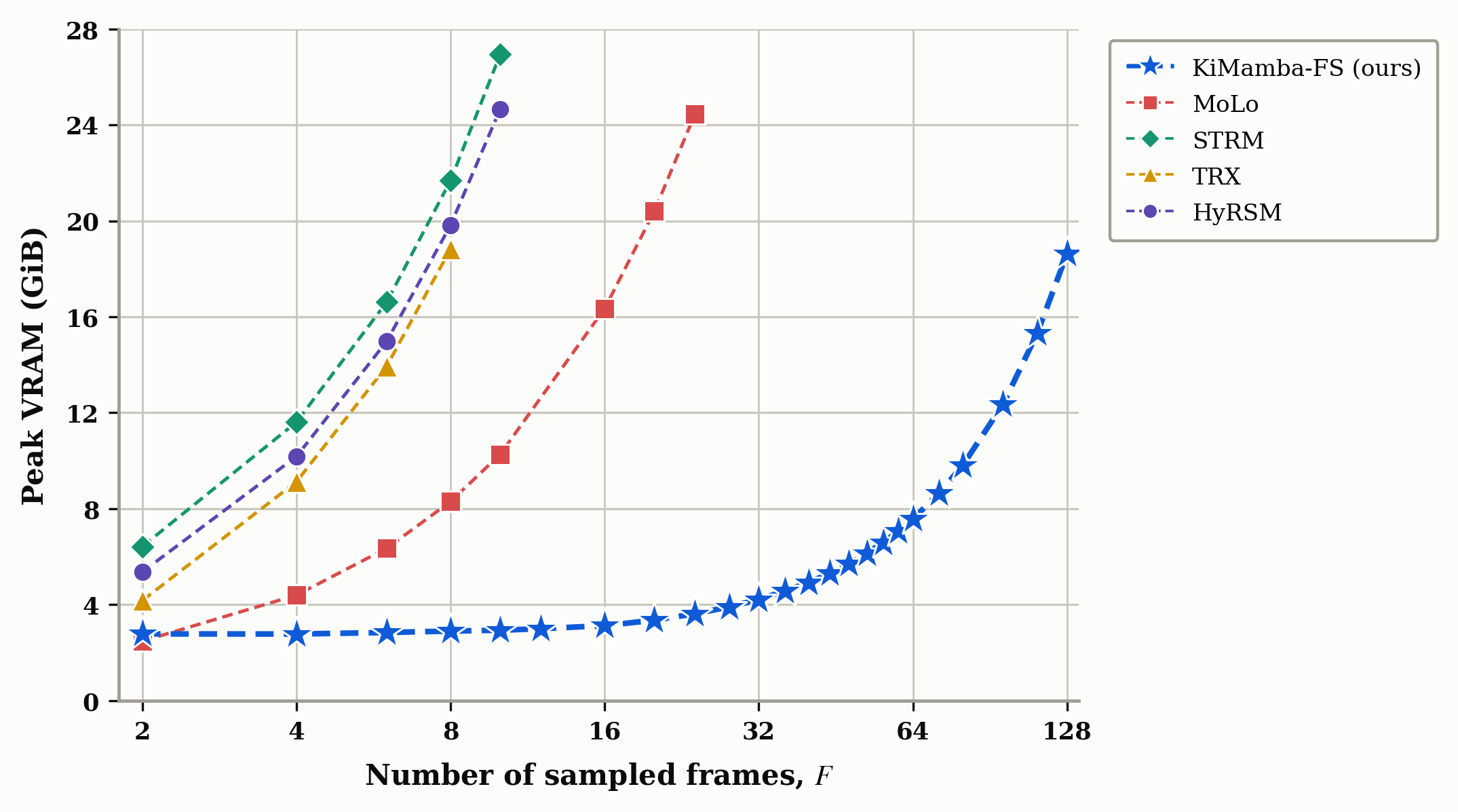}

    \captionof{figure}{
        Peak GPU memory consumption under different numbers of sampled
    frames. KiMamba-FS exhibits a smaller memory footprint and supports
    longer input sequences under the same hardware setting. Missing
    values indicate out-of-memory cases.
    }
    \label{fig:memory_scalability}
\end{minipage}
\par\medskip

%% file: sections/conclusion.tex
\section{Conclusion}
\label{sec:sections/conclusion}
We presented KiMamba-FS, a text-guided Mamba framework for few-shot
sign language recognition. The framework integrates kinematic keyframe selection,
Fragment-Temporal Mamba modeling, competitive scale fusion, and
text-guided contrastive learning. The
keyframe selection strategy uses hand, mouth, and facial motion to
identify informative frames. Fragment Mamba captures local sign-motion
patterns, while Temporal Mamba models dependencies over the reconstructed
sequence. Competitive scale fusion adaptively combines representations
from different temporal granularities, and the contrastive objective
aligns video representations with sign-gloss embeddings during training.

Experiments on WLASL, ASL Citizen, and VSL show that KiMamba-FS
consistently outperforms representative few-shot recognition baselines
across multiple $N$-way $1$-shot settings. Ablation studies further
validate the contributions of kinematic keyframe selection,
Fragment-Temporal Mamba modeling, temporal granularity selection,
cosine-prototype matching, and text-guided contrastive learning.